\documentclass[dvipsnames]{article}
\PassOptionsToPackage{table,xcdraw}{xcolor}
\usepackage[OT1]{fontenc}

\usepackage{nii_report}

\usepackage{amsmath,amsfonts,bm}

\def\eqref#1{equation~\ref{#1}}

\def\1{\bm{1}}

\def\vs{{\bm{s}}}

\DeclareMathAlphabet{\mathsfit}{\encodingdefault}{\sfdefault}{m}{sl}
\SetMathAlphabet{\mathsfit}{bold}{\encodingdefault}{\sfdefault}{bx}{n}

\renewcommand{\eqref}[1]{(\ref{#1})}
\usepackage{hyperref}
\usepackage{url}
\usepackage{booktabs}
\usepackage{amsmath}
\usepackage{amsthm}
\usepackage{mathtools}
\usepackage{soul}

\newtheorem{theorem}{Theorem}[section]
\newtheorem{lemma}[theorem]{Lemma}
\newtheorem{corollary}[theorem]{Corollary}

\newtheorem{assumption}[theorem]{Assumption}
\usepackage{xcolor}
\definecolor{shapecolor}{rgb}{0.0,0.5,0.0}
\usepackage{algorithm}
\usepackage{amsmath}
\usepackage{amssymb}
\usepackage{hyperref}
\usepackage{caption}
\usepackage{booktabs}       
\usepackage{amsfonts}       
\usepackage{nicefrac}       
\usepackage{microtype}      
\usepackage{hyperref}
\usepackage{url}
\usepackage{multirow}
\usepackage{algorithm}
\usepackage{algpseudocode}
\usepackage{xcolor}
\usepackage{adjustbox}
\usepackage{xurl}
\definecolor{fluxblue}{RGB}{25,90,160}

\title{FluxLoRA: Flux-Limited Dynamical Low-Rank Adaptation under Noisy Pseudo-Labels}

\author{%
\textbf{Hongyang He}$^{1,2}$\quad
\textbf{Xinyuan Song}$^{3}$\quad
\textbf{Daizong Liu}$^{4}$\quad
\textbf{Victor Sanchez}$^{1}$\\[4pt]
{\small $^{1}$University of Warwick}\\
{\small $^{2}$National Institute of Informatics (NII)}\\
{\small $^{3}$Emory University\quad $^{4}$Wuhan University}
}
\renewcommand{\today}{2026-12-11}
\newcommand{\NIIWebsite}{https://www.nii.ac.jp/en/}

\newenvironment{theoryrev}{}{}
\newcommand{\optrev}[1]{#1}
\newcommand{\optrevstep}[1]{#1}
\newcommand{\apprev}[1]{#1}
\newcommand{\methodmark}[1]{#1}

\hypersetup{pdftitle={FluxLoRA: Flux-Limited Dynamical Low-Rank Adaptation under Noisy Pseudo-Labels},pdfauthor={Hongyang He; Xinyuan Song; Daizong Liu; Victor Sanchez},pdfsubject={NII Technical Report},pdfkeywords={FluxLoRA, low-rank adaptation, semi-supervised learning}}
\begin{document}

\maketitle

\begin{abstract}
Pseudo-label errors can affect both the values and the subspaces of low-rank
updates of vision foundation models in semi-supervised learning.
To alleviate this, we propose \textbf{FluxLoRA}, which treats per-sample gradients as a
matrix-valued field in the compact adaptation core.
A feature graph and labeled gradient anchors guide nonlinear diffusion,
while a separate reliability gate attenuates the residual directions
that change the adaptation subspaces.
The resulting update is evolved on a low-rank matrix manifold.
We establish conditional properties of the diffusion solution and
instantaneous residual control, without assuming recovery of clean gradients.
We evaluate FluxLoRA on six VTAB tasks with two label budgets each,
as well as CIFAR-10 and CIFAR-100 under limited-label settings.
On VTAB, the reported V-PET integrations reach average accuracies of
67.1\% with CLIP and 69.4\% with DINOv3, exceeding the strongest baseline
averages in our comparison by 6.1 and 4.8 percentage points, respectively.
FluxLoRA also improves accuracy on standard image classification benchmarks, including CIFAR-10 and CIFAR-100.
\end{abstract}
\vfill
\clearpage

\section{Introduction}
\label{sec:introduction}

Vision foundation models (VFMs) provide transferable representations that
are useful when labeled data are scarce~\citep{A28,A29,A30}. In
semi-supervised learning (SSL), parameter-efficient adaptation combines a
small labeled set with pseudo-label supervision from a larger unlabeled
set~\citep{A15,A16,A17}. LoRA and other lightweight adaptation modules reduce
the trainable parameter budget while retaining the pretrained
backbone~\citep{A1,A19,A20,A21,A22}.
However, restricting the number of trainable parameters does not determine
how the model should use gradients from incorrect pseudo-labels.

\begin{figure*}[t]
\centering
\includegraphics[width=\textwidth]{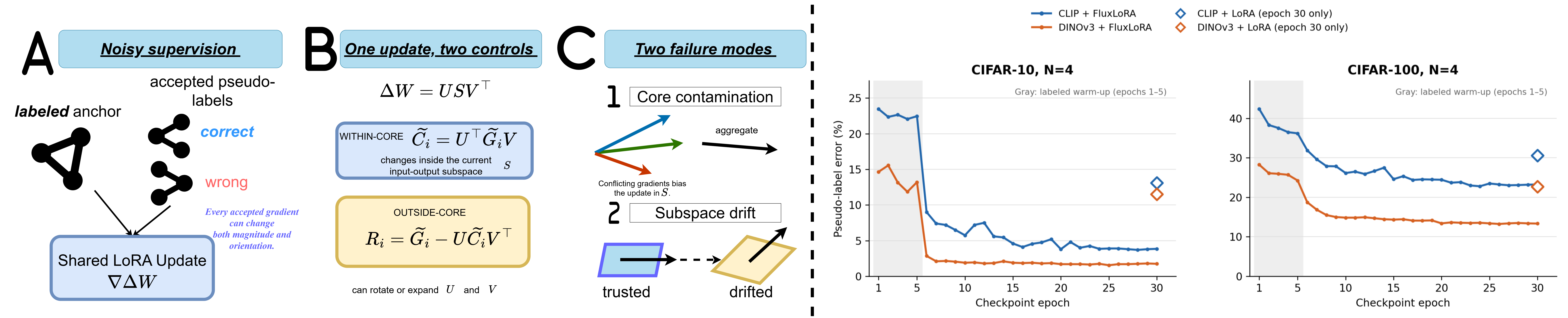}
\caption{
\textbf{Failure anatomy and training behavior of low-rank adaptation.}
\textbf{Left:}
(A) Labeled and pseudo-labeled samples contribute gradients to a shared LoRA update.
(B) Each gradient is separated into a within-core component and an outside-core residual.
(C) Incorrect pseudo-labels can cause core contamination and subspace drift, motivating separate controls.
\textbf{Right:}
Pseudo-label error on CIFAR-10 and CIFAR-100 with $N=4$ labels per class.
Solid curves show FluxLoRA with CLIP (blue) and DINOv3 (orange); hollow diamonds show standard LoRA at epoch 30.
Gray regions mark the labeled-only warm-up.
FluxLoRA achieves lower final error across both datasets and backbones.
}
\label{fig:failure_anatomy}

\end{figure*}

Pseudo-label errors remain a central difficulty. A wrong target produces a
gradient that can reinforce the model's existing mistake through confirmation
bias~\citep{A5,A6}. High confidence is insufficient when predictions are
miscalibrated~\citep{A7,A9,A38}. Existing SSL methods mitigate pseudo-label errors through sample
selection, confidence weighting, and target correction.\cite{supplied01, supplied02, supplied03, supplied04, supplied05, supplied06, supplied07, supplied08}
However, erroneous pseudo-labels can still receive nonzero weights
and influence the adaptation update (Figure~\ref{fig:failure_anatomy}A).
This raises an optimization-level question:
\emph{at a fixed adaptation rank, how should gradients derived from
potentially incorrect pseudo-labels modify the low-rank update?}

We examine this question through an orthogonal factorization
$\Delta W=USV^\top$, where $U$ and $V$ have orthonormal columns. 
For a per-sample pseudo-label gradient $\widetilde G_i$, we define its core
coordinates and outside-core residual as
$\widetilde C_i=U^\top\widetilde G_iV$ and
$R_i=\widetilde G_i-U\widetilde C_iV^\top$, respectively.
The core component changes the update within the current input and output
subspaces. The residual contains the tangent directions that rotate these
subspaces, as well as a normal component removed by fixed-rank tangent
projection (Figure~\ref{fig:failure_anatomy}B).
This distinction exposes two ways in which pseudo-label errors can affect
adaptation: \emph{core contamination}, where erroneous gradients bias the
update within the current subspaces, and \emph{subspace drift}, where
unreliable tangent directions rotate the adaptation subspaces
(Figure~\ref{fig:failure_anatomy}C).
Both effects can occur without changing the rank.
A rank constraint alone therefore does not distinguish reliable from
erroneous contributions to either component.

Motivated by this decomposition, we propose \textbf{FluxLoRA}, an
optimization-level method for low-rank VFM adaptation under noisy
pseudo-label supervision. Its central design combines two complementary
operations: \emph{labeled-anchor-guided core correction} and
\emph{reliability-gated residual updates}.
The first treats per-sample core gradients as a compact matrix-valued
field on a graph of frozen VFM features. Labeled gradients provide fixed
anchors, while flux-limited nonlinear diffusion corrects the core field
through bounded exchanges between neighboring nodes.
This construction builds on graph-based SSL, manifold regularization,
and nonlinear diffusion~\citep{A23,A24,A25,A26,A27}.
The second operation uses prediction reliability and consistency with
the diffusion-adjusted core-gradient field to attenuate each sample's outside-core residual.
Thus, FluxLoRA can modify a sample's within-subspace update while
separately controlling its contribution to subspace rotation.
Unlike assigning a single scalar weight to the entire pseudo-label gradient,
this construction treats its two geometric effects differently. FluxLoRA can therefore complement different SSL methods by using their pseudo-label targets and sample weights to construct the low-rank update.

These operations define a complete update rule at a fixed rank.
A short labeled-only warm-up initializes the adaptation subspaces.
During subsequent SSL training, we combine the diffusion-adjusted
core gradients with the reliability-gated residuals described above.
The resulting update field is aggregated with the labeled gradients,
projected onto the fixed-rank tangent space, and applied through
a low-rank retraction~\citep{A2,A3,A4,ceruti2024parallel}.
We additionally consider adaptive rank as an optional extension for
adjusting capacity during training; neither core correction nor residual
gating requires rank growth or pruning. Here, ``correction'' refers to the transformation induced by
labeled-anchor-guided diffusion; it does not imply recovery of the
gradient obtained from the unknown ground-truth label. \cite{supplied09, supplied10, supplied11, supplied12, supplied13, supplied14, supplied15, supplied16, cao2026moa, he2025semivim, supplied19, he2025trustmatch, supplied21}
The learned update can be merged into the frozen weights after training,
introducing no additional inference operations~\citep{A1}.

We evaluate FluxLoRA across multiple VFM backbones, SSL methods, datasets,
and label budgets. Figure~\ref{fig:failure_anatomy} (right) illustrates
the pseudo-label error achieved by the evaluated FluxLoRA
configurations. To more precisely examine the update mechanism, we also
compare directions from shared checkpoints at matched update norms and
report fixed-rank comparisons with matched labeled-only warm-up and
training schedules. These controlled comparisons address whether the
gradient construction provides benefits beyond initialization, scalar
reweighting, and adaptation capacity. Adaptive-rank results are considered
separately to assess accuracy at different adaptation capacities.

\textbf{Contributions.}
First, we distinguish within-core contamination from subspace-changing
pseudo-label gradient contributions, identifying two effects of pseudo-label
noise that remain present at a fixed adaptation rank.
Second, we introduce FluxLoRA, which combines labeled-anchor-guided,
flux-limited core correction with a separate reliability gate on
outside-core residuals. We establish conditional energy-descent,
finite-step stability, and instantaneous residual-control properties
(Appendix~\ref{app:theory}), without assuming recovery of clean gradients.
Third, we evaluate the method through broad SSL comparisons and
controlled update-direction and fixed-rank experiments, while examining
adaptive rank as an optional capacity extension.

\section{Related Work}
\label{sec:related_work}

\textbf{Semi-supervised learning with vision foundation models.}
Modern SSL methods commonly combine pseudo-labeling with consistency training,
often using weight-averaged teacher predictions~\citep{A18}.
FixMatch retains confident predictions from weakly augmented views, while
FlexMatch and SoftMatch adjust how pseudo-labels are selected or
weighted~\citep{A12,A13,A11}. S2Match further uses self-paced sampling to
control the use of uncertain unlabeled examples~\citep{A8}.
However, incorrect pseudo-labels can be repeatedly reinforced through
confirmation bias, and confidence may not reliably indicate
correctness~\citep{A5,A6,A7,A9,A10}.
Recent VFM-based methods address related problems from the prediction side.
FineSSL corrects bias in foundation-model predictions, V-PET ensembles
complementary predictions from different VFM--PEFT models, and LADaS uses
language information to debias and smooth
pseudo-labels~\citep{A15,A16,A17}.
TrustMatch refines pseudo-labels using trust-aware bias estimates~\citep{he2025trustmatch},
while ReCalMatch calibrates their reliability using visual--semantic
agreement~\citep{hong2026recalmatch}. These methods focus on the quality
of pseudo-label supervision; FluxLoRA instead separates its effects on
within-core updates and subspace-changing directions.

FluxLoRA operates at the gradient-update stage and is complementary
to methods that select, weight, or refine pseudo-labels.
We refer to the SSL method that supplies pseudo-label targets and sample
weights as the base SSL method. Given these targets and weights,
FluxLoRA modifies their contributions to the low-rank update through
core-gradient diffusion and residual gating. \cite{supplied22, supplied24, supplied25, supplied26, he2026token, supplied28, supplied29, supplied30, supplied31}
It does not require a particular pseudo-label refinement method,
but it does require a pseudo-labeling rule.

\textbf{Parameter-efficient and structure-aware adaptation.}
LoRA, visual prompt tuning, AdaptFormer, FacT, and SSF reduce
trainable parameters through low-rank updates, prompts, adapters,
or feature modulation~\citep{A1,A19,A20,A21,A22}.
Heterogeneous MoA combines structurally different adapter experts~\citep{cao2026moa},
and TriNoL routes pseudo-labeled examples to LoRA experts according to
confidence regions~\citep{liu2026trinol}. FluxLoRA uses a different
mechanism: it transforms core-gradient coordinates and separately gates
outside-core residuals within an adapted low-rank matrix. \cite{supplied32, he2026newton, supplied34, hong2026partmatch, he2025trico, supplied37, supplied38, supplied39, liu2026trinol,hong2026recalmatch}
Graph-based SSL propagates information through feature
neighborhoods~\citep{A23,A24,A25}, while nonlinear diffusion
limits smoothing across boundaries~\citep{A26,A27}.
FluxLoRA diffuses an $r\times r$ core-gradient field with labeled
anchors, gates outside-core residuals, and updates the low-rank
matrix on a fixed-rank manifold~\citep{A2,A3,A4,ceruti2024parallel}.
Newton-coupled dual-teacher learning uses curvature-based supervision~\citep{he2026newton},
whereas TRiCo organizes teacher--student interactions through game-theoretic
co-training~\citep{he2025trico}. Our update rule uses labeled-anchor-guided
core diffusion and a fixed-rank tangent projection.
Appendix~\ref{app:extended_related_work} provides further discussion.

\begin{figure*}[t]
    \centering
    \includegraphics[width=\textwidth]{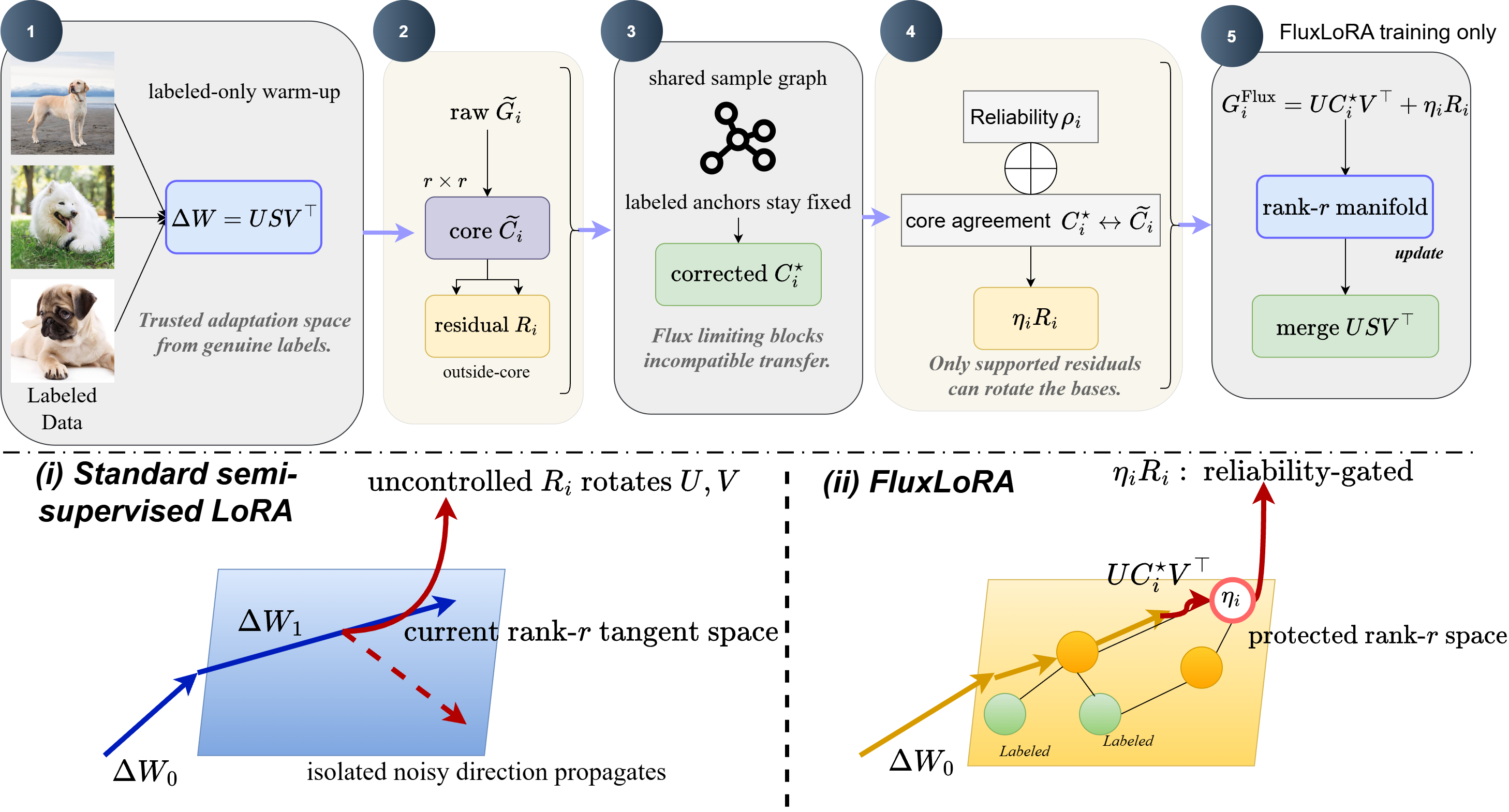}
    \caption{
    \textbf{Overview of FluxLoRA.}
     \textbf{Top:} After labeled-only warm-up, each pseudo-label gradient is split into a core and a residual. Anchor-guided, flux-limited diffusion corrects the core, while reliability gating scales the residual. The resulting gradient is projected onto the fixed-rank tangent space and applied through retraction.
     \textbf{Bottom:} Standard semi-supervised LoRA allows noisy gradients to alter both within-subspace updates and subspace directions. FluxLoRA limits core transfer and suppresses unsupported residual directions.
      }
    \label{fig:fluxlora_overview}
    
\end{figure*}

\section{Method}
\label{sec:method}

\subsection{Overview}
\label{subsec:overview}
We use a labeled set $\mathcal D_l=\{(x_j^l,y_j)\}_{j=1}^{N_l}$ and
an unlabeled set $\mathcal D_u=\{u_i\}_{i=1}^{N_u}$, with
$C_{\mathrm{cls}}\geq2$ classes. The label
$y_j\in\{1,\ldots,C_{\mathrm{cls}}\}$ is a class index;
$\operatorname{onehot}(y_j)$ denotes its one-hot probability vector.
Labeled and unlabeled samples have distinct node identifiers.
FluxLoRA uses the pseudo-label targets and sample weights supplied by
the base SSL method to construct low-rank updates. Algorithm~\ref{alg:lora_vs_fluxlora} summarizes the LoRA and FluxLoRA training procedures.

Let $p_\theta(\cdot)$ and $p_{\bar\theta}(\cdot)$ denote the student and
exponential-moving-average (EMA) teacher prediction functions. Each maps
an input image to a probability vector over the $C_{\mathrm{cls}}$ classes.
With weak and strong augmentations $a_w,a_s$, the teacher's weak-view
output is $q_i=p_{\bar\theta}(a_w(u_i))$, where $q_i(c)$ is the
probability assigned to class $c$. The base SSL method constructs a target
distribution $\widehat q_i$ and a nonnegative scalar weight $w_i$,
including any acceptance mask. The target may be a soft distribution
or a one-hot vector for a hard pseudo-label. Both $\widehat q_i$ and
$w_i$ are detached, meaning that no gradient is propagated through
their construction during the student update.

For nonempty labeled and unlabeled index batches $\mathcal B_l,\mathcal B_u$,
we define the student probability vectors
$p_j^l=p_\theta(x_j^l)$ and $p_i^s=p_\theta(a_s(u_i))$, and losses
$\ell_j^l=\operatorname{CE}(\operatorname{onehot}(y_j),p_j^l)$ and
$\ell_i^u=\operatorname{CE}(\widehat q_i,p_i^s)$.
Here $\operatorname{CE}(q,p)=-\sum_{c=1}^{C_{\mathrm{cls}}}q(c)\log p(c)$.
The SSL objective is $\mathcal L_l+\lambda_u\mathcal L_u$, where
\[
\mathcal L_l=\frac{1}{|\mathcal B_l|}\sum_{j\in\mathcal B_l}\ell_j^l,
\qquad
\mathcal L_u=\frac{1}{|\mathcal B_u|}\sum_{i\in\mathcal B_u}w_i\ell_i^u,
\qquad \lambda_u\geq0.
\]

For an adapted layer, $W_0\in\mathbb R^{d_{\mathrm{out}}\times d_{\mathrm{in}}}$
is frozen, and LoRA parameterizes its update by $\Delta W=BA$, with
$B\in\mathbb R^{d_{\mathrm{out}}\times r}$ and
$A\in\mathbb R^{r\times d_{\mathrm{in}}}$~\citep{A1}.
For an input activation vector $x\in\mathbb R^{d_{\mathrm{in}}}$ to
this linear layer, the output $z\in\mathbb R^{d_{\mathrm{out}}}$ is
\begin{equation}
z=W_0x+\gamma\Delta Wx=W_0x+\gamma BAx,
\qquad \gamma=\alpha/r_0.
\label{eq:lora_forward}
\end{equation}
Here $x$ is a layer activation rather than a raw input image; for a
tokenwise projection it is the activation of one token. The initial
rank is $r_0$, $\alpha>0$ is the LoRA scaling parameter, and $\gamma$
remains fixed if the active rank $r$ changes.
After labeled-only warm-up, a compact SVD gives
\begin{equation}
\Delta W=USV^\top,\qquad U^\top U=V^\top V=I_r,
\label{eq:orthogonal_lora}
\end{equation}
where $U\in\mathbb R^{d_{\mathrm{out}}\times r}$ and
$V\in\mathbb R^{d_{\mathrm{in}}\times r}$ are orthonormal bases,
$S\in\mathbb R^{r\times r}$ is the core, and $I_r$ is the identity.
The fixed-rank formulation below assumes $\operatorname{rank}(\Delta W)=r$,
so that $S$ is nonsingular.
FluxLoRA diffuses per-sample core gradients and gates outside-core
residuals before updating $\Delta W$. The sample graph is shared across
adapted layers; core states, flux thresholds, and matrix updates are
layer-specific (Figure~\ref{fig:fluxlora_overview}). We omit layer indices below.

\subsection{Flux-Limited Core Gradient Field}
\label{subsec:flux_gradient}
We compute the unweighted pseudo-label gradient and its core gradient as
\begin{equation}
\widetilde G_i=\nabla_{\Delta W}\operatorname{CE}(\widehat q_i,p_i^s)
\in\mathbb R^{d_{\mathrm{out}}\times d_{\mathrm{in}}},
\label{eq:raw_pseudo_gradient}
\end{equation}
\begin{equation}
\widetilde C_i=U^\top\widetilde G_iV\in\mathbb R^{r\times r}.
\label{eq:core_gradient}
\end{equation}
We differentiate with respect to the update matrix $\Delta W$ and
apply the sample weight $w_i$ and coefficient $\lambda_u$ when
aggregating the per-sample update fields.
For a linear layer with input activation $x_i$ and output $z_i$, we define
the scaled back-propagated derivative as $b_i=\gamma\nabla_{z_i}\ell_i^u$.
Then, $\widetilde G_i=b_ix_i^\top$ and
$\widetilde C_i=(U^\top b_i)(V^\top x_i)^\top$.
For tokenwise projections, the corresponding outer products are summed
over tokens. These expressions permit core-gradient computation without
materializing each full per-sample matrix.

\textbf{Graph and anchors.}
Let $h_i\in\mathbb R^{d_f}$ be a unit-normalized feature extracted from
the frozen, unadapted VFM using deterministic evaluation transforms,
where $d_f$ is the feature dimension. For graph construction, we assign
$\hat y_i=\arg\max_c q_i(c)$ to an unlabeled node, using the teacher's
weak-view prediction, and $\hat y_j=y_j$ to a labeled node, using its
observed label. These are class indices for graph construction and
anchor retrieval, distinct from the loss targets $\widehat q_i$.
For each labeled graph node $j$, we set
$q_j=\operatorname{onehot}(y_j)$ using its observed label.
We use $\mathcal I_l$ to index all labeled examples and retrieve
a labeled anchor for each unlabeled sample $i\in\mathcal B_u$ as
\begin{equation}
j^\star(i)=\operatorname*{arg\,min}_{j\in\mathcal I_l:\,y_j=\hat y_i}
\|h_i-h_j\|_2^2.
\label{eq:anchor_retrieval}
\end{equation}
We assume that every class has a labeled example and resolve ties
in class assignment and neighbor selection by index order.
We collect the retrieved anchors in the set
$\mathcal A_{\mathcal B}=\{j^\star(i):i\in\mathcal B_u\}$.
We then form the labeled node set
$\mathcal L_{\mathcal B}=\mathcal B_l\cup\mathcal A_{\mathcal B}$
and the graph node set
$\mathcal V_{\mathcal B}=\mathcal B_u\cup\mathcal L_{\mathcal B}$.
We select up to $k$ nearest neighbors per node by feature distance,
excluding the node itself. We retain edges whose endpoints have the same
assigned class and include both orientations of each retained edge.
We also include both orientations of every $(i,j^\star(i))$ edge,
independently of the neighbor truncation. We count repeated nodes and edges once. We denote the resulting symmetric set of ordered edges by
$\mathcal E_{\mathrm{ord}}$ and define the neighbor set as
$\mathcal N(i)=\{j:(i,j)\in\mathcal E_{\mathrm{ord}}\}$.
On this support, we define
\begin{equation}
\omega_{ij}=\mathbf1[\hat y_i=\hat y_j]
\exp\!\left(-\frac{\|h_i-h_j\|_2^2}{\sigma_h^2}
-\frac{\operatorname{JSD}(q_i,q_j)}{\sigma_q^2}\right)a_ia_j;
\label{eq:graph_conductance}
\end{equation}
We set $\omega_{ij}=0$ outside this support. The indicator $\mathbf1[\cdot]$ is one when
its condition holds, $\sigma_h,\sigma_q>0$ are bandwidths, and
$\omega_{ij}=\omega_{ji}$. We set $a_j=1$ for labeled nodes and compute agreement scores for unlabeled nodes as
\[
a_i=a_i^{\mathrm{view}}a_i^{\mathrm{temp}},\qquad
a_i^{\mathrm{view}}=e^{-\operatorname{JSD}(q_i,q_i^s)/\tau_v},\qquad
a_i^{\mathrm{temp}}=e^{-\operatorname{JSD}(q_i,\bar q_i)/\tau_t}.
\]
Here $q_i^s=p_{\bar\theta}(a_s(u_i))$ is the teacher's probability vector
for the strongly augmented view, obtained through an additional forward
pass; it is distinct from the student output $p_i^s$.
The positive temperatures $\tau_v,\tau_t$ control sensitivity to
distributional differences. View agreement compares the current weak-
and strong-view teacher outputs. Temporal agreement compares $q_i$ with
the cached weak-view teacher output $\bar q_i$ from the most recent
previous iteration in which sample $i$ was included in an unlabeled
mini-batch. This is the sample's previous ``visit,'' which need not be
the preceding training iteration or the preceding epoch.
The cache is keyed by sample identifier. On a sample's first visit, we set
$\bar q_i=q_i$, giving $a_i^{\mathrm{temp}}=1$; we overwrite its cache with
the current $q_i$ only after computing agreement. This cache stores a
previous prediction, separately from the parameter EMA of the teacher. This cache stores the previous teacher probability vector for each
sample. Separately, the EMA averages the teacher's effective layer weights
and classification-head parameters

We use natural logarithms and
$\operatorname{JSD}(p,q)=\tfrac12\operatorname{KL}(p\|m)
+\tfrac12\operatorname{KL}(q\|m)$, where $m=(p+q)/2$ and
$\operatorname{KL}(p\|m)=\sum_cp(c)\log[p(c)/m(c)]$, with zero-mass
terms contributing zero. Identical distributions have agreement equal to one;
larger JSD gives smaller agreement. The agreement scores compare the complete teacher probability vectors. 

\textbf{Boundary states and diffusion.}
For each $j\in\mathcal L_{\mathcal B}$, we compute the current labeled loss
$\ell_j^l$ and its gradient $G_j^l=\nabla_{\Delta W}\ell_j^l$, then set
$C_j^l=U^\top G_j^lV$. We use one labeled view per unique labeled node and reuse an
existing batch gradient only for that same view.
We clamp $C_j(\tau)=C_j^l$ during the solve, where $\tau$ denotes diffusion
time. Cached features remain fixed, whereas anchor gradients are
recomputed using the current student at each training iteration.
Retrieved nodes outside $\mathcal B_l$ supply boundary states only;
they do not add terms to $\mathcal L_l$ or its batch gradient.
For an unlabeled node, we initialize $C_i(0)=\widetilde C_i$ and set
\begin{equation}
\rho_i=\exp\!\left(-\frac{\mathsf H(q_i)}{\log C_{\mathrm{cls}}}\right)
a_i\exp\!\left(-\frac{d(h_i,\mathcal F_{\hat y_i})^2}{\sigma_a^2}\right).
\label{eq:pseudo_reliability}
\end{equation}
Here $\mathsf H(q)=-\sum_cq(c)\log q(c)$ is the entropy,
$\mathcal F_c=\{h_j:j\in\mathcal I_l,y_j=c\}$,
$d(h,\mathcal F_c)=\min_{f\in\mathcal F_c}\|h-f\|_2$, and
$\sigma_a>0$ is the labeled-support bandwidth. The reliability score $\rho_i\in[0,1]$ combines predictive
concentration, agreement, and proximity to labeled features of the
assigned class.
With $\kappa>0$, $0<\lambda_{\min}\leq\lambda_{\max}$, and
$\lambda_i=\lambda_{\min}+(\lambda_{\max}-\lambda_{\min})\rho_i$,
we evolve the core-gradient field according to
\begin{equation}
\frac{\partial C_i}{\partial\tau}=
\kappa\sum_{j\in\mathcal N(i)}\omega_{ij}
\psi_\delta(\|C_j-C_i\|_F)(C_j-C_i)
-\lambda_i(C_i-\widetilde C_i),\quad i\in\mathcal B_u,
\label{eq:flux_pde}
\end{equation}
where $\psi_\delta(s)=[1+(s/\delta)^2]^{-1/2}$ for $s\geq0$ and
$\delta>0$ is the flux threshold. Here $\|\cdot\|_F$ is the Frobenius
norm and $\|\cdot\|_2$ is the Euclidean norm for vectors.
The fidelity term retains the raw core gradient more strongly when
$\rho_i$ is larger. The limiter bounds the magnitude of each pairwise
exchange because $s\psi_\delta(s)\leq\delta$.
With the labeled states clamped and the symmetric weights fixed,
this is the gradient flow with respect to the unlabeled states of
\begin{equation}
\mathcal E(\{C_i\})=\frac\kappa2
\sum_{(i,j)\in\mathcal E_{\mathrm{ord}}}\omega_{ij}
\varphi_\delta(\|C_i-C_j\|_F)
+\frac12\sum_{i\in\mathcal B_u}\lambda_i\|C_i-\widetilde C_i\|_F^2,
\label{eq:flux_energy}
\end{equation}
where $\varphi_\delta(s)=\delta^2[\sqrt{1+(s/\delta)^2}-1]$.
The factor $1/2$ in the edge term accounts for the two orientations.

During each solve, the graph, raw gradients, reliabilities, bases,
labeled states, and diffusion parameters remain fixed. Starting from
$C_i^{(0)}=\widetilde C_i$, we apply $K$ synchronous explicit Euler
steps, evaluating every right-hand side in Eq.~\ref{eq:flux_pde}
at the previous diffusion iterate. We denote the core gradient after $K$ diffusion steps by
$C_i^\star=C_i^{(K)}$.
We define the weighted degree of node $i$ as
$d_i=\sum_{j\in\mathcal N(i)}\omega_{ij}$, the sum of its edge
weights, and set $d_{\max}=\max_{i\in\mathcal B_u}d_i$.
We choose the diffusion step size as
\[
\Delta\tau=\min\!\left\{\Delta\tau_0,
\frac{0.9}{\kappa d_{\max}+\lambda_{\max}}\right\},
\]
which matches Eq.~\ref{eq:anchor_safe_step} in
Appendix~\ref{app:flux_configuration}. We compute these weighted
degrees on the final graph, including reverse edges added during
symmetrization and the retrieved-anchor edges. The final neighbor set
can contain more than $k$ nodes, so $k$ does not bound $d_i$.
Parameter values and bandwidth selection are given in
Appendix~\ref{app:flux_configuration}.
Once the per-sample derivatives have been computed, they and the
diffusion states are detached; there is no differentiation through the
solve. We refer to this diffusion transformation as core correction.
Conditional denoising assumptions are stated in Appendix~\ref{app:theory}.

\subsection{Core and Residual Updates}
\label{subsec:low_rank_evolution}
We decompose the raw pseudo-label gradient as
\begin{equation}
\widetilde G_i=U\widetilde C_iV^\top+R_i,
\qquad R_i=\widetilde G_i-U\widetilde C_iV^\top.
\label{eq:gradient_decomposition}
\end{equation}
The residual has zero core projection, $U^\top R_iV=0$, but is not
entirely tangent to the fixed-rank manifold. It contains two tangent
blocks that can change the input and output subspaces, together with
the normal block, $(I-UU^\top)\widetilde G_i(I-VV^\top)$.
The latter is removed by fixed-rank tangent projection. The identity
matrices, $I$, have the corresponding input or output dimensions.
We define
\begin{equation}
\eta_i=\rho_i\exp\!\left(
-\frac{\|C_i^\star-\widetilde C_i\|_F^2}
{\tau_g(\|\widetilde C_i\|_F^2+\epsilon)}\right),
\label{eq:gradient_reliability}
\end{equation}
where $\tau_g>0$ is a gate temperature and $\epsilon>0$ stabilizes
denominators. The gate satisfies $0\leq\eta_i\leq\rho_i\leq1$ and
decreases as the relative discrepancy between the raw and
diffusion-adjusted core gradients increases. We construct the per-sample update
field and batch update field as
\begin{equation}
G_i^{\mathrm{Flux}}=UC_i^\star V^\top+\eta_iR_i,
\label{eq:flux_gradient}
\end{equation}
\begin{equation}
G_{\mathrm{rob}}=G_l+\frac{\lambda_u}{|\mathcal B_u|}
\sum_{i\in\mathcal B_u}w_iG_i^{\mathrm{Flux}},
\qquad G_l=\frac1{|\mathcal B_l|}\sum_{j\in\mathcal B_l}G_j^l.
\label{eq:robust_gradient}
\end{equation}
FluxLoRA uses $G_{\mathrm{rob}}$ to update the low-rank matrix. The sample weight $w_i$ supplied by the base SSL method scales the
entire per-sample update field, whereas the residual gate $\eta_i$
acts only on the outside-core residual.
The graph uses the full unlabeled batch: $w_i=0$ removes a sample's
direct aggregate contribution but not its possible influence through
diffusion on neighboring nodes. The pseudo-label targets and loss weights are
preserved, while the low-rank update direction is changed.

For $\mathcal M_r=\{X\in\mathbb R^{d_{\mathrm{out}}\times d_{\mathrm{in}}}:
\operatorname{rank}(X)=r\}$, the projected flow is
\begin{equation}
\frac{d\Delta W}{ds}=-P_{T_{\Delta W}\mathcal M_r}(G_{\mathrm{rob}}),
\label{eq:dlra_flow}
\end{equation}
where $s$ is optimization time, distinct from diffusion time $\tau$.
At a rank-$r$ matrix $\Delta W$, the tangent-space orthogonal projection
of an ambient matrix $G$ is
\begin{equation}
P_{T_{\Delta W}\mathcal M_r}(G)=UU^\top G+GVV^\top-UU^\top GVV^\top.
\label{eq:tangent_projection}
\end{equation}
In particular, the projected per-sample field is
\[
\begin{aligned}
P_{T_{\Delta W}\mathcal M_r}(G_i^{\mathrm{Flux}})
={}&UC_i^\star V^\top\\
&+\eta_i\bigl[(I-UU^\top)\widetilde G_iVV^\top
+UU^\top\widetilde G_i(I-VV^\top)\bigr].
\end{aligned}
\]
This makes explicit how core correction and residual gating act on
different tangent components. The residual gate attenuates each sample's subspace-changing contribution.

At training iteration $t$, with learning rate $\zeta_t>0$, we apply
\begin{equation}
\Delta W_{t+1}
=\operatorname{Retr}_r\!\left[
\Delta W_t-\zeta_t
P_{T_{\Delta W_t}\mathcal M_r}(G_{\mathrm{rob},t})
\right].
\label{eq:low_rank_retraction}
\end{equation}
Here, $\operatorname{Retr}_r$ denotes a truncated SVD retaining the leading
$r$ singular components of its argument. It gives a rank-at-most-$r$
matrix and is a smooth rank-$r$ local retraction, where the retained
singular values are nonzero and separated from the discarded ones.
We use this local retraction for the fixed-rank update.
The step can be evaluated in augmented bases of dimension at most
$2r$ followed by a small-core SVD. The factors $U,S,V$ are refreshed
from the retracted update before the next iteration.

No momentum, adaptive preconditioning, or weight decay is applied to
$\Delta W$ after warm-up. AdamW updates $A,B$ and the classification
head during labeled-only warm-up. At the SVD transition, factor
optimizer states are discarded and the head's moment states are
retained. Thereafter, the head continues with AdamW on the SSL
objective, while the low-rank matrix follows
Eq.~\ref{eq:low_rank_retraction}.
The EMA teacher is updated after the student update and any optional
rank change, using effective layer weights rather than the
basis-dependent factors, as specified in
Appendix~\ref{app:flux_configuration}.

\paragraph{Optional rank changes.}
Rank changes are separate from Eq.~\ref{eq:low_rank_retraction}.
Let $G_{\mathrm{rel}}=G_l+\lambda_u|\mathcal B_u|^{-1}
\sum_{i\in\mathcal B_u}w_i\eta_iR_i$. The normal-gradient ratio is
\begin{equation}
e_{\mathrm{out}}=
\frac{\|(I-UU^\top)G_{\mathrm{rel}}(I-VV^\top)\|_F}
{\|G_{\mathrm{rel}}\|_F+\epsilon}.
\label{eq:outside_energy}
\end{equation}
The numerator measures the normal component that is discarded by a
fixed-rank tangent update and can be used to identify candidate growth
directions. We use this ratio as the growth diagnostic with the optional
settings described in
Appendix~\ref{app:flux_configuration}. Core correction and residual
gating require neither growth nor pruning. At inference, we merge
$W=W_0+\gamma USV^\top$.

\section{Experimental Setup}
\label{sec:experimental_setup}

We evaluate FluxLoRA on six VTAB tasks with two label budgets each,
and on CIFAR-10/100, using identical data splits across methods.
We use frozen CLIP and DINOv3 ViT-B/16 backbones.
FluxLoRA starts at rank $r_0=4$, with five labeled-only warm-up
epochs and $K=8$ diffusion steps.
We report top-1 accuracy as mean $\pm$ standard deviation over five
runs and average VTAB results equally across the 12 settings.
Appendix~\ref{app:algorithm_comparison_setup} details the datasets,
training protocols, and evaluation metrics;
Appendix~\ref{app:flux_configuration} specifies the FluxLoRA configuration.

\section{Main Result}
\label{sec:Main Result}

\begin{table}[p]
\centering\small
\caption{Average top-1 accuracy (\%). (a) VTAB averages over 12 dataset--budget settings. (b) Five-seed CIFAR results. Full VTAB per-setting means and standard deviations are in Tables~\ref{tab:appx_vtab_detailed_results}--\ref{tab:appx_vtab_detailed_results_last}.}
\label{tab:fluxlora_clip_dinov3_results}
\textbf{(a) VTAB: 12-setting average}\par\smallskip
\begin{tabular}{llrrr}\toprule
Backbone & SSL method & LoRA & AdaptFormer & FluxLoRA\\\midrule
CLIP & Labeled only & 55.8 & 55.5 & 56.7 \\
 & FixMatch & 53.7 & 53.7 & 61.5 \\
 & FlexMatch & 56.2 & 53.9 & 63.5 \\
 & SoftMatch & 59.7 & 56.3 & 65.5 \\
 & FineSSL & 53.9 & 51.6 & 64.5 \\
 & ST & 54.7 & 56.7 & 62.4 \\
 & PET & 59.3 & 59.7 & 65.8 \\
 & V-PET & 60.6 & 61.0 & \textbf{67.1} \\
\midrule
DINOv3 & Labeled only & 60.1 & 58.3 & 61.6 \\
 & FixMatch & 56.0 & 56.4 & 64.9 \\
 & FlexMatch & 57.9 & 55.7 & 66.9 \\
 & SoftMatch & 61.5 & 57.5 & 68.4 \\
 & FineSSL & 56.1 & 53.2 & 67.7 \\
 & ST & 59.2 & 59.9 & 65.9 \\
 & PET & 62.7 & 63.1 & 68.5 \\
 & V-PET & 64.2 & 64.6 & \textbf{69.4} \\
\bottomrule\end{tabular}
\par\bigskip
\textbf{(b) CIFAR-10 and CIFAR-100}\par\smallskip
\setlength{\tabcolsep}{3pt}
\maxsizebox{\linewidth}{!}{\begin{tabular}{llrrrrrrrr}\toprule
 & & \multicolumn{2}{c}{CIFAR-10 $N=1$} & \multicolumn{2}{c}{CIFAR-10 $N=4$} & \multicolumn{2}{c}{CIFAR-100 $N=4$} & \multicolumn{2}{c}{CIFAR-100 $N=100$}\\
Backbone & SSL method & LoRA & FluxLoRA & LoRA & FluxLoRA & LoRA & FluxLoRA & LoRA & FluxLoRA\\\midrule
CLIP & Labeled only & 83.2 & 84.0 & 91.7 & 92.3 & 68.4 & 69.2 & 83.8 & 84.3 \\
 & FixMatch & 85.6 & 90.3 & 94.8 & 97.2 & 72.5 & 77.8 & 86.1 & 87.4 \\
 & FlexMatch & 88.4 & 92.6 & 95.7 & 97.8 & 75.8 & 79.4 & 86.9 & 88.0 \\
 & SoftMatch & 91.3 & 94.1 & 96.8 & 98.2 & 79.6 & 82.1 & 87.8 & 88.6 \\
 & FineSSL & 92.4 & 95.6 & 97.4 & 98.8 & 81.1 & 82.6 & 88.4 & 89.1 \\
 & ST & 87.8 & 91.6 & 95.2 & 97.4 & 74.3 & 78.7 & 85.9 & 87.2 \\
 & PET & 90.7 & 94.0 & 96.5 & 98.1 & 78.8 & 81.9 & 87.5 & 88.5 \\
 & V-PET & 93.1 & 95.9 & 97.6 & 98.7 & 81.6 & 83.5 & 88.6 & 89.4 \\
\midrule
DINOv3 & Labeled only & 87.6 & 88.5 & 94.3 & 94.8 & 75.7 & 76.6 & 88.4 & 88.8 \\
 & FixMatch & 89.1 & 93.5 & 96.6 & 97.9 & 79.3 & 83.4 & 89.6 & 90.5 \\
 & FlexMatch & 91.7 & 95.0 & 97.2 & 98.3 & 82.1 & 85.5 & 90.2 & 91.0 \\
 & SoftMatch & 94.2 & 96.3 & 98.0 & 98.6 & 85.6 & 87.3 & 90.9 & 91.5 \\
 & FineSSL & 95.3 & 96.6 & 98.7 & 98.5 & 87.9 & 88.4 & 91.6 & 92.0 \\
 & ST & 90.8 & 94.2 & 96.8 & 98.0 & 81.2 & 84.6 & 89.8 & 90.7 \\
 & PET & 93.7 & 95.8 & 97.8 & 98.5 & 85.2 & 87.1 & 90.8 & 91.4 \\
 & V-PET & 95.6 & 96.8 & 98.4 & 98.8 & 87.7 & 88.8 & 91.5 & 92.1 \\
\bottomrule\end{tabular}}\end{table}

\begin{figure*}[t]
    \centering
    \includegraphics[width=\textwidth]{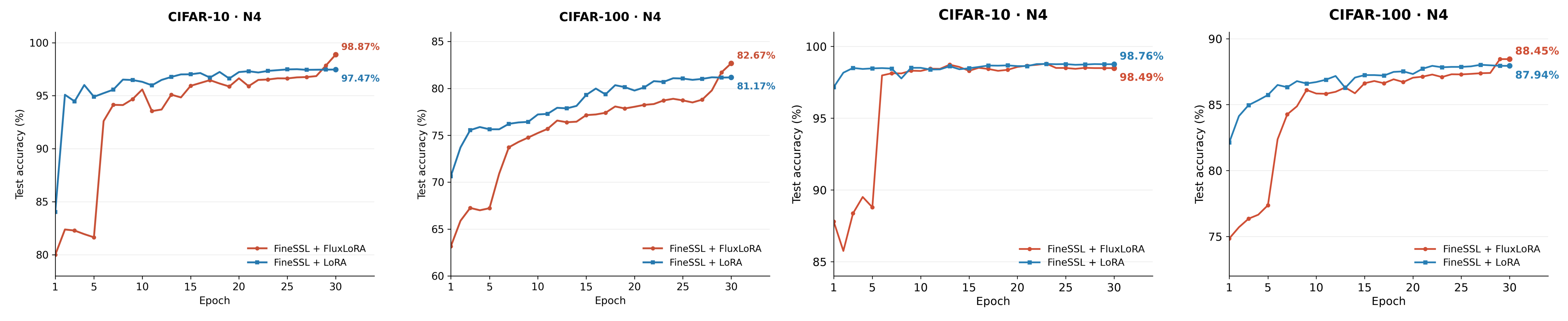}
    \caption{
    \textbf{Training dynamics of FineSSL with standard LoRA and FluxLoRA under the CIFAR-10 and CIFAR-100 N4 settings.}
    From left to right, the first two panels report results with CLIP ViT-B/16, while the last two panels report results with DINOv3 ViT-B/16.
    Each curve shows the test accuracy over 30 training epochs, with the final accuracy marked at the endpoint.
    }
    \label{fig:training_accuracy_curves}

\end{figure*}

Table~\ref{tab:fluxlora_clip_dinov3_results} shows that FluxLoRA improves
the reported accuracy across both backbones and all evaluated SSL methods.
On VTAB, FluxLoRA + V-PET achieves 67.1\% accuracy with CLIP and 69.4\% accuracy with
DINOv3, exceeding the strongest standard PEFT baselines by 6.1 and 4.8
percentage points, respectively. The CIFAR results show larger gains
under smaller label budgets, suggesting that FluxLoRA is particularly
useful when labeled supervision is scarce.
Figure~\ref{fig:training_accuracy_curves} further shows that FluxLoRA
starts from a lower accuracy but achieves a higher final accuracy in three
of the four plotted comparisons; DINOv3 on CIFAR-10 is the exception.

\section{Ablation Study}
\label{sec:ablation}

\begin{table}[htbp]
\centering\small
\caption{Component ablation on VTAB-SSL with V-PET. Average top-1 accuracy (\%) is reported over 12 dataset--budget settings. Each variant removes or replaces one mechanism. Avg. $\Delta$ is the mean change relative to the complete configuration across CLIP and DINOv3.}
\label{tab:main_component_ablation}
\setlength{\tabcolsep}{4pt}
\maxsizebox{\linewidth}{!}{\begin{tabular}{llccc}
\toprule
Component & Variant & CLIP & DINOv3 & Avg. $\Delta$\\
\midrule
Full method & \textbf{Complete configuration} & \textbf{67.1} & \textbf{69.4} & {} \\
Adaptive rank & Fixed rank & 66.4 & 68.8 & $-0.65$ \\
Manifold evolution & Euclidean factor update & 65.8 & 67.9 & $-1.40$ \\
Initialization & No labeled-only warm-up & 65.0 & 67.6 & $-1.95$ \\
Residual gating & No residual gate ($\eta_i=1$) & 64.6 & 66.7 & $-2.60$ \\
Flux limiting & Linear diffusion ($\psi_\delta=1$) & 63.9 & 66.5 & $-3.05$ \\
Core diffusion & No core diffusion ($K=0$) & 63.1 & 65.7 & $-3.85$ \\
Labeled anchoring & No labeled anchors & 62.0 & 64.9 & $-4.80$ \\
\bottomrule\end{tabular}}\end{table}

\textbf{Ablation protocol.}
We remove or replace one component at a time, keeping the other settings
unchanged. Table~\ref{tab:main_component_ablation} reports average accuracy
over 12 VTAB-SSL settings with CLIP and DINOv3, using V-PET as the base
SSL method. Accuracy changes average over both backbones.

\textbf{Component contributions.}
Removing labeled anchors causes the largest mean accuracy drop of 4.80
percentage points. Disabling core-gradient diffusion reduces accuracy by
3.85 points, while replacing flux-limited diffusion with linear diffusion
reduces it by 3.05 points. Removing residual gating or labeled-only warm-up
also lowers accuracy, whereas Euclidean factor updates and fixed-rank
adaptation produce smaller drops.

\begin{figure*}[t]
    \centering
    \includegraphics[width=\textwidth]{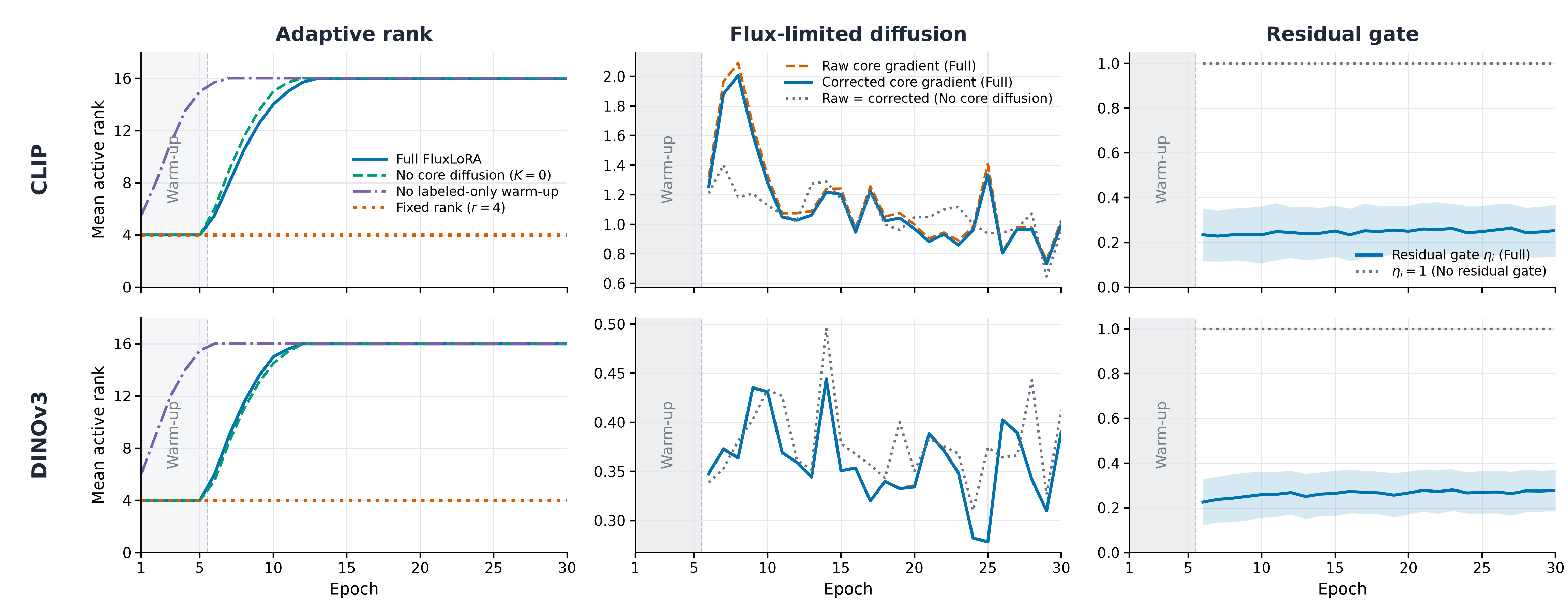}
    \caption{
    \textbf{Mechanism-level diagnostics of FluxLoRA with CLIP (top) and DINOv3 (bottom).}
    Left: evolution of the mean active rank.
    Middle: magnitudes of the raw and diffusion-adjusted LoRA core gradients.
    Right: evolution of the residual gate $\eta_i$.
    }
    \label{fig:mechanism_diagnostics}

\end{figure*}

\textbf{Mechanism-level diagnostics.}
Figure~\ref{fig:mechanism_diagnostics} shows that adaptive variants
reach similar final mean ranks near 16 but follow different rank
trajectories. After warm-up, diffusion adjusts core-gradient magnitudes,
and residual gates below one attenuate outside-core contributions.

\begin{table*}[t]
\centering
\caption{
Direction quality and controlled comparisons of FluxLoRA.
(a) Matched-checkpoint, norm-matched one-step interventions.
Paired $\Delta$ denotes the mean cross-entropy change relative to
scalar reliability weighting ($\rho$); negative values indicate
a larger loss reduction.
(b) End-to-end comparisons on CIFAR-10 and CIFAR-100 with $N=4$.
All configurations use DINOv3, the same labeled-only warm-up,
data splits, and training schedule.
Fixed-rank configurations use $r=16$.
}
\label{tab:matched_intervention}

\small
\setlength{\tabcolsep}{7pt}
\renewcommand{\arraystretch}{1.12}

\textbf{(a) Local update quality on CIFAR-100 with N = 4 (protocol and metric definitions are in Appendix~\ref{app:one_step_intervention})}
\par\smallskip
\begin{tabular}{lccc}
\toprule
Direction construction
& \shortstack{Mean\\$\Delta\mathrm{CE}\downarrow$}
& \shortstack{Descent\\rate (\%)$\uparrow$}
& \shortstack{Paired $\Delta$\\vs.\ $\rho\downarrow$} \\
\midrule
Raw aggregate
& $-0.007$
& $58.0$
& $+0.003$ \\
Scalar reliability ($\rho$)
& $-0.010$
& $68.0$
& $0.000$ \\
Scalar consistency gate ($\eta$)
& $-0.009$
& $66.0$
& $+0.001$ \\
\textbf{FluxLoRA gradient}
& $\mathbf{-0.012}$
& $\mathbf{73.0}$
& $\mathbf{-0.002}$ \\
\bottomrule
\end{tabular}

\par\medskip
\textbf{(b) End-to-end comparisons with controlled capacity and initialization }
\par\smallskip
\maxsizebox{\textwidth}{!}{
\begin{tabular}{llccc}
\toprule
Configuration
& Rank
& \shortstack{CIFAR-10\\Accuracy (\%)$\uparrow$}
& \shortstack{CIFAR-100\\Accuracy (\%)$\uparrow$}
& \shortstack{Adapter\\parameters (M)} \\
\midrule

LoRA + labeled warm-up
& Fixed 16
& $98.0$
& $87.9$
& $0.590$\\

Manifold update + scalar reliability only
& Fixed 16
& $98.3$
& $87.7$
& $0.602$\\

FluxLoRA + constant residual gate
& Fixed 16
& $98.1$
& $87.5$
& $0.602$\\

FluxLoRA
& Fixed 16
& $98.4$
& $88.0$
& $0.602$\\

FluxLoRA
& Adaptive $4\text{--}16$
& $98.5$
& $88.4$
& $0.148\text{--}0.602$\\

\bottomrule
\end{tabular}
}

\end{table*}

\textbf{Controlled comparisons.}
Table~\ref{tab:matched_intervention}(a) compares one-step updates from
matched checkpoints at matched update norms. FluxLoRA achieves a mean
$\Delta\mathrm{CE}$ of $-0.012$ and a descent rate of $73\%$, compared
with $-0.010$ and $68\%$ for scalar reliability weighting.

Table~\ref{tab:matched_intervention}(b) controls labeled-only warm-up
and the training schedule. At rank 16, FluxLoRA reaches 98.4\% on
CIFAR-10 and 88.0\% on CIFAR-100, compared with 98.0\% and 87.9\%
for LoRA and 98.3\% and 87.7\% for scalar reliability weighting.
Adaptive rank reaches 98.5\% and 88.4\%, respectively.

\textbf{Training and deployment complexity.}
Core-gradient diffusion costs $O(K|\mathcal E_u|r^2)$ per layer, where
$\mathcal E_u$ contains ordered edges originating at unlabeled nodes.
This expression describes the diffusion operation rather than a measured
end-to-end training cost. We merge the learned update into the frozen
weights for inference.

\section{Conclusion}
\label{sec:conclusion}

We introduce FluxLoRA to address core contamination and subspace drift
during low-rank VFM adaptation under noisy pseudo-labels.
Our key innovation combines labeled-anchor-guided core diffusion with
separate reliability-gated residual updates on a low-rank matrix manifold.
Theoretically, we characterize the geometric effects of pseudo-label
gradients and establish conditional energy-descent, finite-step stability,
and instantaneous residual-control properties.
Experiments across datasets, label budgets, SSL methods, and backbones
show improved accuracy, with no additional inference operations
after weight merging.

\bibliography{references}
\bibliographystyle{nii_report}

\clearpage

\appendix
\section*{Appendix}

\section{Theoretical Analysis}
\label{app:theory}

\subsection{Matrix-Valued Graph Signal Denoising}
\begin{theoryrev}
Throughout this appendix, $H$ denotes the matrix of labeled boundary
sources, whereas $\mathsf H$ denotes prediction entropy and
$\operatorname{CE}$ denotes cross-entropy. The spectral-gap lower bound
is $\underline\sigma_t$, distinct from the fixed LoRA scale $\gamma$.
For a matrix, $\|\cdot\|_2$ denotes the spectral norm; $\langle A,B\rangle_F
=\operatorname{tr}(A^\top B)$ is the Frobenius inner product.
Diffusion is analyzed on the full graph independently of sample weights;
sample weights enter the aggregate-update and trajectory bounds.
\end{theoryrev}

We first analyze the continuous core-gradient dynamics underlying Eq.~\ref{eq:flux_pde}. Throughout this analysis, the graph weights in Eq.~\ref{eq:graph_conductance}, the reliabilities in Eq.~\ref{eq:pseudo_reliability}, the labeled boundary states, and the low-rank bases in Eq.~\ref{eq:orthogonal_lora} are held fixed during a single diffusion solve. The following result establishes that the flux limiter gives uniformly bounded edge influence and that the resulting dynamics admit a strongly convex variational formulation with a unique globally attracting equilibrium.

\begin{lemma}[Bounded flux and well-posedness of the core-gradient diffusion]
\label{lem:flux_wellposed}
Assume that the graph in Eq.~\ref{eq:graph_conductance} has symmetric weights $\omega_{ij}=\omega_{ji}\geq0$, that the labeled states are fixed throughout the diffusion solve, and that $0<\lambda_{\min}\leq\lambda_i\leq\lambda_{\max}$. Let $X=(C_i)_{i\in\mathcal B_u}$ with $\|X\|^2=\sum_{i\in\mathcal B_u}\|C_i\|_F^2$. Then, the flux induced by Eq.~\ref{eq:flux_pde} is uniformly bounded, Eq. ~\ref{eq:flux_pde} is then the negative gradient flow of Eq.~\ref{eq:flux_energy}, and $\mathcal E$ is $\lambda_{\min}$-strongly convex with a unique minimizer $X^\infty$. Moreover,
\begin{equation}
\frac{d}{d\tau}\mathcal E(X(\tau))=-\|\nabla\mathcal E(X(\tau))\|^2\leq0,
\label{eq:theory_energy_decay}
\end{equation}
and
\begin{equation}
\|X(\tau)-X^\infty\|\leq e^{-\lambda_{\min}\tau}\|X(0)-X^\infty\|.
\label{eq:theory_contraction}
\end{equation}
\end{lemma}

\begin{proof}
We define the flux associated with the limiter in Eq.~\ref{eq:flux_pde} by
\begin{equation}
F_\delta(D)=\psi_\delta(\|D\|_F)D=\frac{D}{\sqrt{1+\|D\|_F^2/\delta^2}}.
\label{eq:theory_flux}
\end{equation}
Its norm satisfies
\begin{equation}
\begin{aligned}
\|F_\delta(D)\|_F &= \frac{\|D\|_F}{\sqrt{1+\|D\|_F^2/\delta^2}} \\
&= \frac{\delta\|D\|_F}{\sqrt{\delta^2+\|D\|_F^2}} \\
&\leq \delta.
\end{aligned}
\label{eq:theory_flux_bound}
\end{equation}

For $D=C_i-C_j$, the edge potential $\varphi_\delta$ in Eq.~\ref{eq:flux_energy} satisfies
\begin{equation}
\begin{aligned}
\nabla_D\varphi_\delta(\|D\|_F) &= \nabla_D\left[\delta^2\left(\sqrt{1+\frac{\|D\|_F^2}{\delta^2}}-1\right)\right] \\
&= \delta^2\frac{1}{2}\left(1+\frac{\|D\|_F^2}{\delta^2}\right)^{-1/2}\frac{2D}{\delta^2} \\
&= \frac{D}{\sqrt{1+\|D\|_F^2/\delta^2}} \\
&= F_\delta(D).
\end{aligned}
\label{eq:theory_flux_potential_gradient}
\end{equation}
Differentiating again gives
\begin{equation}
\begin{aligned}
\nabla_D^2\varphi_\delta(\|D\|_F) &= \nabla_D\left[\left(1+\frac{\|D\|_F^2}{\delta^2}\right)^{-1/2}D\right] \\
&= \left(1+\frac{\|D\|_F^2}{\delta^2}\right)^{-1/2}I-\frac{1}{\delta^2}\left(1+\frac{\|D\|_F^2}{\delta^2}\right)^{-3/2}(D\otimes D).
\end{aligned}
\label{eq:theory_flux_hessian}
\end{equation}
For $\langle D,H\rangle_F=0$,
\begin{equation}
\begin{aligned}
\nabla_D^2\varphi_\delta(\|D\|_F)[H] &= \left(1+\frac{\|D\|_F^2}{\delta^2}\right)^{-1/2}H-\frac{1}{\delta^2}\left(1+\frac{\|D\|_F^2}{\delta^2}\right)^{-3/2}\langle D,H\rangle_FD \\
&= \left(1+\frac{\|D\|_F^2}{\delta^2}\right)^{-1/2}H,
\end{aligned}
\label{eq:theory_tangent_hessian}
\end{equation}
while in the radial direction,
\begin{equation}
\begin{aligned}
\nabla_D^2\varphi_\delta(\|D\|_F)[D] &= \left(1+\frac{\|D\|_F^2}{\delta^2}\right)^{-1/2}D-\frac{\|D\|_F^2}{\delta^2}\left(1+\frac{\|D\|_F^2}{\delta^2}\right)^{-3/2}D \\
&= \left(1+\frac{\|D\|_F^2}{\delta^2}\right)^{-3/2}D.
\end{aligned}
\label{eq:theory_radial_hessian}
\end{equation}
Therefore,
\begin{equation}
0<\left(1+\frac{\|D\|_F^2}{\delta^2}\right)^{-3/2}\leq\left(1+\frac{\|D\|_F^2}{\delta^2}\right)^{-1/2}\leq1,
\label{eq:theory_hessian_eigenvalues}
\end{equation}
and hence
\begin{equation}
0\preceq\nabla_D^2\varphi_\delta(\|D\|_F)\preceq I.
\label{eq:theory_edge_convexity}
\end{equation}

Using Eq.~\ref{eq:flux_energy}, the symmetry of $\omega_{ij}$, and Eq.~\ref{eq:theory_flux_potential_gradient},
\begin{equation}
\begin{aligned}
\nabla_{C_i}\mathcal E(X) &= \kappa\sum_{j\in\mathcal N(i)}\omega_{ij}F_\delta(C_i-C_j)+\lambda_i(C_i-\widetilde C_i) \\
&= -\kappa\sum_{j\in\mathcal N(i)}\omega_{ij}F_\delta(C_j-C_i)+\lambda_i(C_i-\widetilde C_i),
\end{aligned}
\label{eq:theory_energy_gradient}
\end{equation}
so Eq.~\ref{eq:flux_pde} gives
\begin{equation}
\begin{aligned}
-\nabla_{C_i}\mathcal E(X) &= \kappa\sum_{j\in\mathcal N(i)}\omega_{ij}F_\delta(C_j-C_i)-\lambda_i(C_i-\widetilde C_i) \\
&= \kappa\sum_{j\in\mathcal N(i)}\omega_{ij}\psi_\delta(\|C_j-C_i\|_F)(C_j-C_i)-\lambda_i(C_i-\widetilde C_i) \\
&= \frac{\partial C_i}{\partial\tau}.
\end{aligned}
\label{eq:theory_pde_identity}
\end{equation}
Thus, collecting all unlabeled states,
\begin{equation}
\frac{dX}{d\tau}=-\nabla\mathcal E(X).
\label{eq:theory_gradient_flow}
\end{equation}

For any perturbation $Z=(Z_i)_{i\in\mathcal B_u}$, with perturbations of the clamped labeled states set to zero, Eq.~\ref{eq:theory_edge_convexity} gives
\begin{equation}
\begin{aligned}
\langle Z,\nabla^2\mathcal E(X)Z\rangle &= \frac{\kappa}{2}\sum_{(i,j)\in\mathcal E_{\mathrm{ord}}}\omega_{ij}\left\langle Z_i-Z_j,\nabla_D^2\varphi_\delta(\|C_i-C_j\|_F)[Z_i-Z_j]\right\rangle_F+\sum_{i\in\mathcal B_u}\lambda_i\|Z_i\|_F^2 \\
&\geq \sum_{i\in\mathcal B_u}\lambda_i\|Z_i\|_F^2 \\
&\geq \lambda_{\min}\sum_{i\in\mathcal B_u}\|Z_i\|_F^2 \\
&= \lambda_{\min}\|Z\|^2.
\end{aligned}
\label{eq:theory_strong_convexity}
\end{equation}
Thus, $\mathcal E$ is $\lambda_{\min}$-strongly convex. Since $\varphi_\delta\geq0$,
\begin{equation}
\begin{aligned}
\mathcal E(X) &\geq \frac{1}{2}\sum_{i\in\mathcal B_u}\lambda_i\|C_i-\widetilde C_i\|_F^2 \\
&\geq \frac{\lambda_{\min}}{2}\sum_{i\in\mathcal B_u}\|C_i-\widetilde C_i\|_F^2,
\end{aligned}
\label{eq:theory_coercivity}
\end{equation}
so $\mathcal E$ is coercive and therefore admits a unique minimizer $X^\infty$ satisfying
\begin{equation}
\nabla\mathcal E(X^\infty)=0.
\label{eq:theory_stationarity}
\end{equation}

Equation~\ref{eq:theory_edge_convexity}, the finiteness of the graph, and $\lambda_i\leq\lambda_{\max}$ imply that $\nabla\mathcal E$ is globally Lipschitz. Hence, Eq.~\ref{eq:theory_gradient_flow} admits a unique global solution. Along this solution,
\begin{equation}
\begin{aligned}
\frac{d}{d\tau}\mathcal E(X(\tau)) &= \left\langle\nabla\mathcal E(X(\tau)),\frac{dX(\tau)}{d\tau}\right\rangle \\
&= -\left\langle\nabla\mathcal E(X(\tau)),\nabla\mathcal E(X(\tau))\right\rangle \\
&= -\|\nabla\mathcal E(X(\tau))\|^2 \\
&\leq 0.
\end{aligned}
\label{eq:theory_energy_decay_proof}
\end{equation}
Finally, by Eq.~\ref{eq:theory_stationarity} and the $\lambda_{\min}$-strong convexity,
\begin{equation}
\begin{aligned}
\frac{1}{2}\frac{d}{d\tau}\|X(\tau)-X^\infty\|^2 &= \left\langle X(\tau)-X^\infty,\frac{dX(\tau)}{d\tau}\right\rangle \\
&= -\left\langle X(\tau)-X^\infty,\nabla\mathcal E(X(\tau))-\nabla\mathcal E(X^\infty)\right\rangle \\
&\leq -\lambda_{\min}\|X(\tau)-X^\infty\|^2.
\end{aligned}
\label{eq:theory_contraction_differential}
\end{equation}
Applying Gr\"onwall's inequality,
\begin{equation}
\begin{aligned}
\|X(\tau)-X^\infty\|^2 &\leq e^{-2\lambda_{\min}\tau}\|X(0)-X^\infty\|^2, \\
\|X(\tau)-X^\infty\| &\leq e^{-\lambda_{\min}\tau}\|X(0)-X^\infty\|.
\end{aligned}
\label{eq:theory_contraction_proof}
\end{equation}
\end{proof}

Lemma~\ref{lem:flux_wellposed} establishes that, for fixed graph weights, reliabilities, labeled states, and low-rank bases, Eq.~\ref{eq:flux_pde} defines a well-posed continuous gradient flow with a unique equilibrium and monotonically decreasing energy. Corollary~\ref{cor:bounded_influence} further shows that the nonlinear flux limits the instantaneous effect of corrupted neighbors by their total graph conductance, rather than by the magnitude of their gradient discrepancies.

\begin{corollary}[Bounded influence of corrupted neighbors]
\label{cor:bounded_influence}
Under Lemma~\ref{lem:flux_wellposed}, let $\mathcal N_b(i)\subseteq\mathcal N(i)$ denote any set of corrupted neighbors of node $i$. Then, their instantaneous contribution to the diffusion update satisfies
\begin{equation}
\left\|\kappa\sum_{j\in\mathcal N_b(i)}\omega_{ij}F_\delta(C_j-C_i)\right\|_F
\leq
\kappa\delta\sum_{j\in\mathcal N_b(i)}\omega_{ij}.
\label{eq:bounded_neighbor_influence}
\end{equation}
\end{corollary}
Hence, the influence of arbitrarily large corrupted gradient discrepancies is controlled by the total conductance of the corrupted neighborhood rather than by their magnitudes.

\begin{proof}
By the triangle inequality and Eq.~\ref{eq:theory_flux_bound},
\begin{equation}
\begin{aligned}
\left\|\kappa\sum_{j\in\mathcal N_b(i)}\omega_{ij}F_\delta(C_j-C_i)\right\|_F
&\leq
\kappa\sum_{j\in\mathcal N_b(i)}\omega_{ij}\|F_\delta(C_j-C_i)\|_F \\
&\leq
\kappa\delta\sum_{j\in\mathcal N_b(i)}\omega_{ij}.
\end{aligned}
\label{eq:bounded_neighbor_influence_proof}
\end{equation}
\end{proof}

The implementation in Sec.~\ref{subsec:flux_gradient}, however, does not evolve Eq.~\ref{eq:flux_pde} to equilibrium, but applies only $K$ explicit steps with step size $\Delta\tau$. We therefore analyze this finite-step discretization and derive sufficient step-size conditions under which it preserves the descent structure of Eq.~\ref{eq:flux_energy}.

\begin{assumption}[Explicit diffusion step size]
\label{ass:explicit_step}
Let
\begin{equation}
d_i=\sum_{j\in\mathcal N(i)}\omega_{ij}, \qquad d_{\max}=\max_{i\in\mathcal B_u}d_i, \qquad L_\star=2\kappa d_{\max}+\lambda_{\max}.
\label{eq:explicit_lipschitz_constant}
\end{equation}
The explicit diffusion step size satisfies
\begin{equation}
0<\Delta\tau<\frac{2}{L_\star}.
\label{eq:explicit_step_condition}
\end{equation}
\end{assumption}

\begin{lemma}[Descent and stability of the explicit diffusion step]
\label{lem:explicit_step}
Under the hypotheses of Lemma~\ref{lem:flux_wellposed}, define
\[
d_i=\sum_{j\in\mathcal N(i)}\omega_{ij},
\qquad
d_{\max}=\max_{i\in\mathcal B_u}d_i,
\qquad
L_\star=2\kappa d_{\max}+\lambda_{\max}.
\]
Here, each weighted degree sums the incident edge weights in the
symmetric graph used for diffusion, including edges to clamped labeled nodes. Then,  $\nabla\mathcal E$ is $L_\star$-Lipschitz.

\noindent\textnormal{(i) Energy descent.}
Under Assumption~\ref{ass:explicit_step}, namely
$0<\Delta\tau<2/L_\star$, the explicit Euler update
\begin{equation}
X^{(k+1)}
=
X^{(k)}-\Delta\tau\nabla\mathcal E(X^{(k)})
\label{eq:explicit_gradient_step}
\end{equation}
satisfies
\begin{equation}
\begin{aligned}
\mathcal E(X^{(k+1)})
&\leq
\mathcal E(X^{(k)})
-\Delta\tau
\left(1-\frac{L_\star\Delta\tau}{2}\right)
\|\nabla\mathcal E(X^{(k)})\|^2 \\
&\leq \mathcal E(X^{(k)}).
\end{aligned}
\label{eq:explicit_energy_descent}
\end{equation}
The decrease is strict whenever
$\nabla\mathcal E(X^{(k)})\neq 0$.

\noindent\textnormal{(ii) Convex-combination stability.}
If, in addition,
\begin{equation}
\Delta\tau(\kappa d_i+\lambda_i)\leq 1
\qquad
\text{for every }i\in\mathcal B_u,
\label{eq:explicit_convex_condition}
\end{equation}
each unlabeled-node update is a convex combination of its
current state, its neighbors' current states, and its raw
core gradient $\widetilde C_i$.
A sufficient uniform condition is
\begin{equation}
0<\Delta\tau
\leq \frac{1}{\kappa d_{\max}+\lambda_{\max}}.
\label{eq:explicit_uniform_convex_condition}
\end{equation}
With $C_i^{(0)}=\widetilde C_i$ and fixed labeled states
$C_j^\ell$, this implies, for every finite $k$,
\begin{equation}
\max_{i\in\mathcal B_u}\|C_i^{(k)}\|_F
\leq M_0,
\qquad
M_0:=
\max\left\{
\max_{i\in\mathcal B_u}\|\widetilde C_i\|_F,\,
\max_{j\in\mathcal L_{\mathcal B}}\|C_j^\ell\|_F
\right\},
\label{eq:explicit_uniform_state_bound}
\end{equation}
where $\mathcal L_{\mathcal B}$ denotes the clamped labeled nodes
in the diffusion graph.
\end{lemma}

\begin{proof}
We first establish the Lipschitz bound and energy descent,
and then prove the convex-combination property under its
additional step-size condition.

By Eq.~\ref{eq:theory_flux_hessian},
\begin{equation}
0\preceq
\nabla_D^2\varphi_\delta(\|D\|_F)
\preceq I.
\label{eq:explicit_edge_hessian_bound}
\end{equation}
For a perturbation $Z=(Z_i)_{i\in\mathcal B_u}$, extend
$Z_j=0$ to the clamped labeled nodes. Since
$\mathcal E_{\mathrm{ord}}$ contains both orientations of
each edge and $\omega_{ij}=\omega_{ji}$,
\begin{equation}
\begin{aligned}
\langle Z,\nabla^2\mathcal E(X)Z\rangle
&=
\frac{\kappa}{2}
\sum_{(i,j)\in\mathcal E_{\mathrm{ord}}}
\omega_{ij}
\left\langle
Z_i-Z_j,\,
\nabla_D^2\varphi_\delta(\|C_i-C_j\|_F)
[Z_i-Z_j]
\right\rangle_F \\
&\quad+
\sum_{i\in\mathcal B_u}\lambda_i\|Z_i\|_F^2 \\
&\leq
\frac{\kappa}{2}
\sum_{(i,j)\in\mathcal E_{\mathrm{ord}}}
\omega_{ij}\|Z_i-Z_j\|_F^2
+\lambda_{\max}\|Z\|^2 \\
&\leq
\kappa
\sum_{(i,j)\in\mathcal E_{\mathrm{ord}}}
\omega_{ij}
\bigl(\|Z_i\|_F^2+\|Z_j\|_F^2\bigr)
+\lambda_{\max}\|Z\|^2 \\
&=
2\kappa\sum_{i\in\mathcal B_u}d_i\|Z_i\|_F^2
+\lambda_{\max}\|Z\|^2 \\
&\leq
(2\kappa d_{\max}+\lambda_{\max})\|Z\|^2
=
L_\star\|Z\|^2.
\end{aligned}
\label{eq:explicit_hessian_upper_bound}
\end{equation}
Together with convexity of $\mathcal E$, this gives
\begin{equation}
0\preceq\nabla^2\mathcal E(X)\preceq L_\star I,
\label{eq:explicit_hessian_operator_bound}
\end{equation}
and therefore
\begin{equation}
\|\nabla\mathcal E(Y)-\nabla\mathcal E(X)\|
\leq L_\star\|Y-X\|.
\label{eq:explicit_gradient_lipschitz}
\end{equation}

Applying the smoothness inequality to
Eq.~\ref{eq:explicit_gradient_step} yields
\begin{equation}
\begin{aligned}
\mathcal E(X^{(k+1)})
&\leq
\mathcal E(X^{(k)})
+
\left\langle
\nabla\mathcal E(X^{(k)}),
X^{(k+1)}-X^{(k)}
\right\rangle \\
&\quad+
\frac{L_\star}{2}
\|X^{(k+1)}-X^{(k)}\|^2 \\
&=
\mathcal E(X^{(k)})
-\Delta\tau
\left(1-\frac{L_\star\Delta\tau}{2}\right)
\|\nabla\mathcal E(X^{(k)})\|^2.
\end{aligned}
\label{eq:explicit_descent_derivation}
\end{equation}
Since $0<\Delta\tau<2/L_\star$, the coefficient of the
squared gradient norm is positive. Thus
\begin{equation}
\mathcal E(X^{(k+1)})<\mathcal E(X^{(k)})
\quad\text{whenever}\quad
\nabla\mathcal E(X^{(k)})\neq0.
\label{eq:explicit_strict_descent}
\end{equation}
This proves part~\textnormal{(i)}.

For part~\textnormal{(ii)}, we define
\begin{equation}
b_{ij}^{(k)}
=
\omega_{ij}\psi_\delta
\left(\|C_j^{(k)}-C_i^{(k)}\|_F\right).
\label{eq:explicit_effective_conductance}
\end{equation}
The flux limiter satisfies $0<\psi_\delta(s)\leq1$,
whereas graph weights may vanish. Hence, 
\begin{equation}
0\leq b_{ij}^{(k)}\leq\omega_{ij}.
\label{eq:explicit_conductance_bound}
\end{equation}
The nodewise explicit update can be written as
\begin{equation}
\begin{aligned}
C_i^{(k+1)}
&=
\left[
1-\Delta\tau
\left(
\kappa\sum_{j\in\mathcal N(i)}b_{ij}^{(k)}
+\lambda_i
\right)
\right]C_i^{(k)} \\
&\quad+
\Delta\tau\kappa
\sum_{j\in\mathcal N(i)}
b_{ij}^{(k)}C_j^{(k)}
+\Delta\tau\lambda_i\widetilde C_i.
\end{aligned}
\label{eq:explicit_node_update}
\end{equation}
Using Eq.~\ref{eq:explicit_conductance_bound} and the
additional condition in Eq.~\ref{eq:explicit_convex_condition},
\begin{equation}
\begin{aligned}
1-\Delta\tau
\left(
\kappa\sum_{j\in\mathcal N(i)}b_{ij}^{(k)}
+\lambda_i
\right)
&\geq
1-\Delta\tau(\kappa d_i+\lambda_i) \\
&\geq0.
\end{aligned}
\label{eq:explicit_self_weight_nonnegative}
\end{equation}
All other coefficients are nonnegative, and
\begin{equation}
\left[
1-\Delta\tau
\left(\kappa\sum_j b_{ij}^{(k)}+\lambda_i\right)
\right]
+\Delta\tau\kappa\sum_j b_{ij}^{(k)}
+\Delta\tau\lambda_i
=1.
\label{eq:explicit_weights_sum}
\end{equation}
Thus,  Eq.~\ref{eq:explicit_node_update} is a convex
combination. The condition in Eq.~\ref{eq:explicit_uniform_convex_condition}
implies Eq.~\ref{eq:explicit_convex_condition} because
$d_i\leq d_{\max}$ and $\lambda_i\leq\lambda_{\max}$.

Finally, the initial unlabeled states and the fixed labeled
states have Frobenius norms bounded by $M_0$.
Convexity of the Frobenius norm and induction on $k$
therefore establish Eq.~\ref{eq:explicit_uniform_state_bound}.
\end{proof}

Lemma~\ref{lem:explicit_step} separates two properties of
the finite-$K$ diffusion solver.
Assumption~\ref{ass:explicit_step} guarantees energy descent,
whereas the additional
condition in Eq.~\ref{eq:explicit_convex_condition} guarantees
nonnegative mixing coefficients and the uniform state bound.
The latter does not follow from the energy-descent condition
alone. Under the standing assumption $\lambda_{\max}>0$,
the uniform bound in Eq.~\ref{eq:explicit_uniform_convex_condition}
is sufficient for both properties, since
\[
\frac{1}{\kappa d_{\max}+\lambda_{\max}}
<
\frac{2}{2\kappa d_{\max}+\lambda_{\max}}.
\]
These guarantees concern numerical stability of the diffusion
solve; they do not by themselves establish recovery of clean
core gradients or improvement of the training objective.
We next examine gradient estimation under an explicit
graph-smooth signal model.

\begin{theoryrev}
\begin{assumption}[Graph-consistent clean field and conditional noise]
\label{ass:gradient_denoising}
Let $\mathcal U=\mathcal B_u$ denote the $n$ unlabeled nodes
and $\mathcal L=\mathcal L_{\mathcal B}$ the clamped labeled nodes,
including retrieved anchors.
Fix symmetric nonnegative conductances $b_{ij}=b_{ji}\geq0$,
with $b_{ii}=0$, and labeled core-gradient states
$\{C_a^\ell\}_{a\in\mathcal L}$.

We define the Dirichlet graph Laplacian $L_b\in\mathbb R^{n\times n}$
and the boundary source $H=(H_i)_{i\in\mathcal U}$ by
\begin{equation}
\begin{aligned}
(L_b)_{ii}
&=
\sum_{\substack{j\in\mathcal U\\j\neq i}}b_{ij}
+\sum_{a\in\mathcal L}b_{ia},\\
(L_b)_{ij}
&=-b_{ij},\qquad i\neq j,\\
H_i
&=\sum_{a\in\mathcal L}b_{ia}C_a^\ell.
\end{aligned}
\label{eq:denoising_dirichlet_definition}
\end{equation}
Let $\Lambda=\operatorname{diag}(\lambda_i)$ with
$\lambda_i>0$, and let $\kappa>0$.

Let $X^\dagger$ denote the core gradients obtained from correct labels.
We assume that the clean core-gradient field
$X^\dagger=(C_i^\dagger)_{i\in\mathcal U}$
is consistent with the labeled boundary states:
\begin{equation}
L_bX^\dagger=H.
\label{eq:clean_graph_consistency}
\end{equation}
The raw field satisfies
\begin{equation}
\begin{aligned}
\widetilde X&=X^\dagger+\Xi,\\
\mathbb E[\operatorname{vec}(\Xi)\mid\mathcal F]&=0,\\
\mathbb E[
\operatorname{vec}(\Xi)\operatorname{vec}(\Xi)^\top
\mid\mathcal F]
&=\sigma^2 I_{nr^2},
\qquad \sigma^2>0.
\end{aligned}
\label{eq:gradient_noise_model}
\end{equation}
Here, $\mathcal F$ collects the fixed graph, fidelity
coefficients, labeled boundary states, and clean field.
The conditional moment assumptions are modeling assumptions;
they do not follow merely from freezing the conductances
during a diffusion solve.
The uncentered consistency condition is $L_bX^\dagger=H$,
not $L_bX^\dagger=0$. If $X_h$ is a harmonic extension satisfying
$L_bX_h=H$, then and only under this consistency assumption, the
centered field $Y^\dagger=X^\dagger-X_h$ satisfies $L_bY^\dagger=0$.
Neither anchor connectivity nor freezing the graph guarantees clean-field
consistency or the conditional noise model. These assumptions describe
the fixed-conductance model, not a guarantee for the state-dependent,
finite-step nonlinear solver used during training.
\end{assumption}
\end{theoryrev}

\begin{lemma}[Mean-square denoising of the core-gradient field]
\label{lem:gradient_denoising}
Under Assumption~\ref{ass:gradient_denoising}, consider the
fixed-conductance diffusion
\begin{equation}
\frac{dX}{d\tau}
=
-\kappa(L_bX-H)-\Lambda(X-\widetilde X).
\label{eq:denoising_affine_flow}
\end{equation}
Its unique equilibrium satisfies
\begin{equation}
X^\infty-X^\dagger
=
(\kappa L_b+\Lambda)^{-1}\Lambda\Xi.
\label{eq:denoising_error_operator}
\end{equation}
Moreover,
\begin{equation}
\begin{aligned}
\mathbb E[
\|X^\infty-X^\dagger\|^2\mid\mathcal F]
&=
\sigma^2r^2\operatorname{tr}
\left[
(\kappa L_b+\Lambda)^{-1}
\Lambda^2
(\kappa L_b+\Lambda)^{-1}
\right]\\
&\leq
\sigma^2r^2n\\
&=
\mathbb E[
\|\widetilde X-X^\dagger\|^2\mid\mathcal F].
\end{aligned}
\label{eq:denoising_mse_bound}
\end{equation}
If $L_b\neq0$, the inequality is strict:
\begin{equation}
\mathbb E[
\|X^\infty-X^\dagger\|^2\mid\mathcal F]
<
\mathbb E[
\|\widetilde X-X^\dagger\|^2\mid\mathcal F].
\label{eq:denoising_strict_improvement}
\end{equation}
Here, $\|X\|^2=\sum_{i\in\mathcal U}\|C_i\|_F^2$.
\end{lemma}

\begin{proof}
We set $A=\kappa L_b+\Lambda$.
The Dirichlet graph Laplacian is positive semidefinite:
for any $z\in\mathbb R^n$,
\begin{equation}
z^\top L_bz
=
\frac12\sum_{i,j\in\mathcal U}
b_{ij}(z_i-z_j)^2
+
\sum_{i\in\mathcal U}\sum_{a\in\mathcal L}
b_{ia}z_i^2
\geq0.
\label{eq:denoising_laplacian_psd}
\end{equation}
Since $\Lambda\succ0$, we have $A\succ0$.
Thus, the affine flow has a unique equilibrium satisfying
\begin{equation}
AX^\infty=\kappa H+\Lambda\widetilde X.
\label{eq:denoising_equilibrium}
\end{equation}
By Eq.~\ref{eq:clean_graph_consistency},
\begin{equation}
AX^\dagger
=
\kappa H+\Lambda X^\dagger.
\label{eq:denoising_clean_identity}
\end{equation}
Subtracting these identities gives
\begin{equation}
\begin{aligned}
A(X^\infty-X^\dagger)&=\Lambda\Xi,\\
X^\infty-X^\dagger&=S\Xi,
\qquad S:=A^{-1}\Lambda.
\end{aligned}
\label{eq:denoising_error_solution}
\end{equation}

We next establish that $S$ is entrywise nonnegative
and has rows that sum up to one, at most.
First, $A^{-1}$ is entrywise nonnegative.
To see this, let $Az=y$ with $y\geq0$ entrywise.
If $z_i<0$ is a minimum entry of $z$, then
\begin{equation}
\begin{aligned}
(Az)_i
&=
\lambda_i z_i
+\kappa\sum_{\substack{j\in\mathcal U\\j\neq i}}
b_{ij}(z_i-z_j)
+\kappa\sum_{a\in\mathcal L}b_{ia}z_i\\
&<0,
\end{aligned}
\end{equation}
contradicting $y_i\geq0$.
Hence $z\geq0$, proving the claim.

Let
\[
h_i=\sum_{a\in\mathcal L}b_{ia}.
\]
Then $h=L_b\mathbf1\geq0$, and
$A\mathbf1=\Lambda\mathbf1+\kappa h$.
Consequently,
\begin{equation}
S\geq0\quad\text{entrywise},
\qquad
S\mathbf1
=
\mathbf1-\kappa A^{-1}h
\leq\mathbf1.
\label{eq:denoising_operator_bound}
\end{equation}
Furthermore,
$S_{ii}=\lambda_i(A^{-1})_{ii}>0$ because $A^{-1}\succ0$.

Using the conditional noise covariance,
\begin{equation}
\begin{aligned}
\mathbb E[
\|X^\infty-X^\dagger\|^2\mid\mathcal F]
&=
\mathbb E[\|S\Xi\|^2\mid\mathcal F]\\
&=
\sigma^2r^2\operatorname{tr}(S^\top S)\\
&=
\sigma^2r^2\operatorname{tr}
\left[A^{-1}\Lambda^2A^{-1}\right].
\end{aligned}
\label{eq:denoising_corrected_mse}
\end{equation}
For each row of $S$, nonnegativity and the row-sum bound give
\begin{equation}
\sum_{j=1}^n S_{ij}^2
\leq
\left(\sum_{j=1}^n S_{ij}\right)^2
\leq1.
\end{equation}
Summing over rows,
\begin{equation}
\operatorname{tr}(S^\top S)
=
\sum_{i,j=1}^n S_{ij}^2
\leq n.
\label{eq:denoising_mse_comparison}
\end{equation}
Meanwhile,
\begin{equation}
\mathbb E[
\|\widetilde X-X^\dagger\|^2\mid\mathcal F]
=
\mathbb E[\|\Xi\|^2\mid\mathcal F]
=
\sigma^2r^2n.
\label{eq:denoising_raw_mse}
\end{equation}
This proves the non-strict bound.

For strictness, equality in
$\operatorname{tr}(S^\top S)\leq n$
would require equality in both rowwise inequalities
for every row.
Each row would therefore contain exactly one nonzero
entry, equal to one.
Since $S_{ii}>0$, that entry must be the diagonal entry,
so $S=I$.
But $A^{-1}\Lambda=I$ implies
$A=\Lambda$, hence $\kappa L_b=0$.
Because $\kappa>0$, this contradicts $L_b\neq0$.
Thus,
\begin{equation}
L_b\neq0
\quad\Longrightarrow\quad
\operatorname{tr}(S^\top S)<n,
\label{eq:denoising_mse_strict}
\end{equation}
and $\sigma^2>0$ yields the strict mean-square improvement.
\end{proof}

Lemma~\ref{lem:gradient_denoising} establishes conditional
mean-square improvement for a fixed-conductance equilibrium
with heterogeneous fidelity coefficients.
The result relies on nonnegative graph conductances,
exact consistency of the clean field with the labeled
boundary states, and conditional isotropic noise.
It does not assert contraction for every individual noise
realization, nor does it directly establish denoising for
the finite-step, state-dependent nonlinear solver used
in training.

\begin{corollary}[Spectral bias--variance tradeoff]
\label{cor:bias_variance}
Consider the fixed-conductance model of
Assumption~\ref{ass:gradient_denoising}, retaining its
conditional noise assumptions but relaxing the clean-field
consistency condition in
Eq.~\ref{eq:clean_graph_consistency}.
Assume homogeneous fidelity $\Lambda=\lambda I$,
where $\lambda>0$.

Let $X_h$ be a fixed harmonic extension of the labeled
boundary states, satisfying
\begin{equation}
L_bX_h=H,
\label{eq:bias_variance_harmonic_extension}
\end{equation}
and define
\[
Y^\dagger=X^\dagger-X_h,
\qquad
Y^\infty=X^\infty-X_h.
\]
For any connected component without a labeled boundary,
choose the constant component of $X_h$ to be zero.
\begin{theoryrev}
Here, the centered clean field obeys
$L_bY^\dagger=L_bX^\dagger-H$, which need not vanish because this
corollary relaxes exact boundary consistency. The homogeneous equation
$L_bY^\dagger=0$ applies only when
Eq.~\ref{eq:clean_graph_consistency} also holds.
\end{theoryrev}
Let
\begin{equation}
L_b=Q\operatorname{diag}(\mu_1,\ldots,\mu_n)Q^\top,
\qquad
\widehat Y^\dagger=Q^\top Y^\dagger,
\qquad
\widehat\Xi=Q^\top\Xi,
\label{eq:bias_variance_spectrum}
\end{equation}
where $Q^\top Q=I$ and $\mu_\ell\geq0$.
The centered equilibrium estimator then satisfies
\begin{equation}
\widehat Y_\ell^\infty
=
\frac{\lambda}{\lambda+\kappa\mu_\ell}
\left(
\widehat Y_\ell^\dagger+\widehat\Xi_\ell
\right).
\label{eq:graph_spectral_filter}
\end{equation}
Consequently,
\begin{equation}
\begin{aligned}
\mathbb E\!\left[
\|X^\infty-X^\dagger\|^2
\mid\mathcal F
\right]
&=
\sum_{\ell=1}^{n}
\left(
\frac{\kappa\mu_\ell}{\lambda+\kappa\mu_\ell}
\right)^2
\|\widehat Y_\ell^\dagger\|_F^2 \\
&\quad+
\sigma^2r^2
\sum_{\ell=1}^{n}
\left(
\frac{\lambda}{\lambda+\kappa\mu_\ell}
\right)^2.
\end{aligned}
\label{eq:bias_variance_decomposition}
\end{equation}
The first term is the squared bias relative to the clean
field, and the second is the conditional noise variance.
For a fixed graph and boundary, increasing $\kappa/\lambda$
makes the bias term nondecreasing and the variance term
nonincreasing.
\end{corollary}

\begin{proof}
The equilibrium equation with homogeneous fidelity is
\begin{equation}
(\kappa L_b+\lambda I)X^\infty
=
\kappa H+\lambda(X^\dagger+\Xi).
\label{eq:bias_variance_equilibrium}
\end{equation}
Since $L_bX_h=H$, subtracting
\[
(\kappa L_b+\lambda I)X_h
=
\kappa H+\lambda X_h
\]
gives
\begin{equation}
(\kappa L_b+\lambda I)Y^\infty
=
\lambda(Y^\dagger+\Xi).
\label{eq:bias_variance_centered_equilibrium}
\end{equation}
Applying the orthogonal eigenbasis $Q$ yields
Eq.~\ref{eq:graph_spectral_filter}. Therefore,
\begin{equation}
\begin{aligned}
\widehat Y_\ell^\infty-\widehat Y_\ell^\dagger
&=
-\frac{\kappa\mu_\ell}{\lambda+\kappa\mu_\ell}
\widehat Y_\ell^\dagger
+
\frac{\lambda}{\lambda+\kappa\mu_\ell}
\widehat\Xi_\ell.
\end{aligned}
\label{eq:bias_variance_error}
\end{equation}
Conditionally on $\mathcal F$, the eigenbasis $Q$ and
the centered clean field are fixed.
Orthogonality of $Q$ and the conditional isotropic
noise assumption imply
\begin{equation}
\mathbb E[\widehat\Xi_\ell\mid\mathcal F]=0,
\qquad
\mathbb E[
\|\widehat\Xi_\ell\|_F^2\mid\mathcal F
]
=
\sigma^2r^2.
\label{eq:bias_variance_noise_moments}
\end{equation}
Thus, the bias--noise cross term vanishes.
Since
$X^\infty-X^\dagger=Y^\infty-Y^\dagger$,
orthogonality also gives
\[
\|X^\infty-X^\dagger\|^2
=
\sum_{\ell=1}^{n}
\|\widehat Y_\ell^\infty-\widehat Y_\ell^\dagger\|_F^2.
\]
Taking conditional expectations proves
Eq.~\ref{eq:bias_variance_decomposition}.
The monotonicity statements follow directly from the
two spectral factors.
\end{proof}

Corollary~\ref{cor:bias_variance} identifies the
fixed-conductance, homogeneous-fidelity equilibrium
as a graph low-pass filter on deviations from the
harmonic extension of the labeled boundary states.
Stronger diffusion suppresses noise in modes with
positive eigenvalues, but also attenuates clean-field
deviations in those modes.
Modes with $\mu_\ell=0$ are unchanged.
Consequently, without exact graph consistency,
stronger diffusion need not reduce the total
mean-square error.
This spectral characterization concerns the equilibrium
of the simplified fixed-conductance model, rather than
the finite-step nonlinear solver used in training.

\subsection{Low-rank gradient decomposition and subspace protection}
Lemmas~\ref{lem:flux_wellposed}--\ref{lem:gradient_denoising} analyze the correction of the within-core gradient field. We now turn to the complementary geometric effect of pseudo-label noise on the low-rank adaptation subspaces. Using the orthogonal factorization in Eq.~\ref{eq:orthogonal_lora} and the tangent projection in Eq.~\ref{eq:tangent_projection}, the following result separates an arbitrary pseudo-label gradient into components that modify the current core coordinates, rotate the current input and output subspaces, or lie outside the fixed-rank tangent space.

\begin{theorem}[Low-rank gradient decomposition and subspace protection]
\label{thm:gradient_geometry}
Let $\Delta W=USV^\top\in\mathcal M_r$ satisfy Eq.~\ref{eq:orthogonal_lora}. For any pseudo-label gradient $\widetilde G_i$, its tangent projection admits an orthogonal decomposition into a within-subspace core component and a subspace-changing component:
\begin{equation}
P_{T_{\Delta W}\mathcal M_r}(\widetilde G_i)=U\widetilde C_iV^\top+\mathcal Q(\widetilde G_i).
\label{eq:tangent_core_subspace}
\end{equation}
For the protected gradient in Eq.~\ref{eq:flux_gradient},
\begin{equation}
P_{T_{\Delta W}\mathcal M_r}(G_i^{\mathrm{Flux}})=UC_i^\star V^\top+\eta_i\mathcal Q(\widetilde G_i),
\qquad
\|\mathcal Q(G_i^{\mathrm{Flux}})\|_F\leq\rho_i\|\mathcal Q(\widetilde G_i)\|_F\leq\|\mathcal Q(\widetilde G_i)\|_F.
\label{eq:flux_subspace_contraction}
\end{equation}
\end{theorem}
Thus, FluxLoRA independently corrects the within-subspace coordinates while reliability-gating the component that can change the low-rank adaptation subspaces.

\begin{proof}
Using $P_U+(I-P_U)=I$ and $P_V+(I-P_V)=I$,
\begin{equation}
\begin{aligned}
\widetilde G_i &= [P_U+(I-P_U)]\widetilde G_i[P_V+(I-P_V)] \\
&= P_U\widetilde G_iP_V+(I-P_U)\widetilde G_iP_V+P_U\widetilde G_i(I-P_V)+(I-P_U)\widetilde G_i(I-P_V) \\
&= \mathcal C(\widetilde G_i)+\mathcal Q(\widetilde G_i)+\mathcal N(\widetilde G_i).
\end{aligned}
\label{eq:gradient_decomposition_derivation}
\end{equation}
By Eq.~\ref{eq:core_gradient},
\begin{equation}
\begin{aligned}
\mathcal C(\widetilde G_i) &= P_U\widetilde G_iP_V \\
&= UU^\top\widetilde G_iVV^\top \\
&= U(U^\top\widetilde G_iV)V^\top \\
&= U\widetilde C_iV^\top.
\end{aligned}
\label{eq:core_component_derivation}
\end{equation}

Since $P_U(I-P_U)=0$ and $P_V(I-P_V)=0$, the four matrix blocks generated by the two orthogonal projector pairs are mutually orthogonal under the Frobenius inner product. In particular,
\begin{equation}
\begin{aligned}
\langle \mathcal C(\widetilde G_i),(I-P_U)\widetilde G_iP_V\rangle_F &= 0, \\
\langle \mathcal C(\widetilde G_i),P_U\widetilde G_i(I-P_V)\rangle_F &= 0, \\
\langle \mathcal C(\widetilde G_i),\mathcal N(\widetilde G_i)\rangle_F &= 0, \\
\langle (I-P_U)\widetilde G_iP_V,P_U\widetilde G_i(I-P_V)\rangle_F &= 0, \\
\langle \mathcal Q(\widetilde G_i),\mathcal N(\widetilde G_i)\rangle_F &= 0.
\end{aligned}
\label{eq:gradient_component_orthogonality}
\end{equation}
Therefore,
\begin{equation}
\begin{aligned}
\|\widetilde G_i\|_F^2 &= \|\mathcal C(\widetilde G_i)+\mathcal Q(\widetilde G_i)+\mathcal N(\widetilde G_i)\|_F^2 \\
&= \|\mathcal C(\widetilde G_i)\|_F^2+\|\mathcal Q(\widetilde G_i)\|_F^2+\|\mathcal N(\widetilde G_i)\|_F^2.
\end{aligned}
\label{eq:gradient_energy_decomposition_proof}
\end{equation}

Using Eq.~\ref{eq:tangent_projection},
\begin{equation}
\begin{aligned}
P_{T_{\Delta W}\mathcal M_r}(\widetilde G_i) &= P_U\widetilde G_i+\widetilde G_iP_V-P_U\widetilde G_iP_V \\
&= P_U\widetilde G_i[P_V+(I-P_V)]+[P_U+(I-P_U)]\widetilde G_iP_V-P_U\widetilde G_iP_V \\
&= P_U\widetilde G_iP_V+P_U\widetilde G_i(I-P_V)+(I-P_U)\widetilde G_iP_V \\
&= \mathcal C(\widetilde G_i)+\mathcal Q(\widetilde G_i).
\end{aligned}
\label{eq:tangent_decomposition_derivation}
\end{equation}
Using Eq.~\ref{eq:gradient_decomposition} and the decomposition above,
\begin{equation}
\begin{aligned}
R_i &= \widetilde G_i-U\widetilde C_iV^\top \\
&= \widetilde G_i-\mathcal C(\widetilde G_i) \\
&= \mathcal Q(\widetilde G_i)+\mathcal N(\widetilde G_i).
\end{aligned}
\label{eq:residual_geometric_decomposition}
\end{equation}
Applying Eq.~\ref{eq:tangent_projection} to Eq.~\ref{eq:flux_gradient},
\begin{equation}
\begin{aligned}
P_{T_{\Delta W}\mathcal M_r}(G_i^{\mathrm{Flux}}) &= P_{T_{\Delta W}\mathcal M_r}(UC_i^\star V^\top+\eta_iR_i) \\
&= UC_i^\star V^\top+\eta_iP_{T_{\Delta W}\mathcal M_r}(R_i) \\
&= UC_i^\star V^\top+\eta_i\mathcal Q(\widetilde G_i).
\end{aligned}
\label{eq:flux_tangent_decomposition_proof}
\end{equation}
Finally, Eq.~\ref{eq:gradient_reliability} and Eq.~\ref{eq:pseudo_reliability} give
\begin{equation}
\begin{aligned}
0\leq\eta_i &= \rho_i\exp\left(-\frac{\|C_i^\star-\widetilde C_i\|_F^2}{\tau_g(\|\widetilde C_i\|_F^2+\epsilon)}\right) \\
&\leq \rho_i \\
&\leq 1,
\end{aligned}
\label{eq:gate_bound_geometry}
\end{equation}
and hence
\begin{equation}
\begin{aligned}
\|\mathcal Q(G_i^{\mathrm{Flux}})\|_F &= \|\eta_i\mathcal Q(\widetilde G_i)\|_F \\
&= \eta_i\|\mathcal Q(\widetilde G_i)\|_F \\
&\leq \rho_i\|\mathcal Q(\widetilde G_i)\|_F \\
&\leq \|\mathcal Q(\widetilde G_i)\|_F.
\end{aligned}
\label{eq:flux_subspace_contraction_proof}
\end{equation}
\end{proof}

Theorem~\ref{thm:gradient_geometry} shows that low rank alone does not make pseudo-label updates noise-robust. A pseudo-label gradient can perturb the coordinates represented inside the current adaptation subspaces through $\mathcal C(\widetilde G_i)$ and can independently rotate those subspaces through $\mathcal Q(\widetilde G_i)$. FluxLoRA treats these two effects separately: diffusion replaces the noisy core component by $UC_i^\star V^\top$, while the gate $\eta_i$ directly contracts the subspace-changing tangent component. The normal component is removed by fixed-rank manifold projection and contributes only when rank expansion is explicitly permitted.

\subsection{Subspace Stability under Reliability-Gated Updates}
\label{subsec:subspace_stability}

\begin{theoryrev}
Theorem~\ref{thm:gradient_geometry} gives a per-sample contraction at a
shared model state. We next bound subspace motion along one trajectory
on a fixed-rank interval; we do not compare complete training trajectories.

\begin{assumption}[Nondegenerate fixed-rank interval]
\label{ass:subspace_gap}
Fix a finite interval $t=t_0,\ldots,T$ on which every
$\Delta W_t=U_tS_tV_t^\top\in\mathcal M_r$ has the same rank $r$.
No rank growth or pruning occurs on any transition in this interval.
At each step, the update is exactly the unpreconditioned truncated-SVD
step in Eq.~\ref{eq:low_rank_retraction}. Define
$D_t=P_{T_{\Delta W_t}\mathcal M_r}(G_{\mathrm{rob},t})$ and assume
\begin{equation}
\sigma_r(\Delta W_t)\geq\underline\sigma_t>0,
\qquad
\varepsilon_t:=\frac{\zeta_t\|D_t\|_F}{\underline\sigma_t}\leq\frac14.
\label{eq:subspace_gap}
\end{equation}
The gap and step-size conditions are assumptions on the realized
trajectory, not consequences of reliability gating.
\end{assumption}

For two $r$-dimensional subspaces with orthonormal bases $U_a,U_b$, we define
\begin{equation}
d_{\mathrm{Gr}}(U_a,U_b)=\|\Theta(U_a,U_b)\|_2,
\label{eq:grassmann_distance}
\end{equation}
where $\Theta$ is the vector of principal angles. In what follows,
$\mathcal Q_t$ is the subspace-changing tangent operator evaluated at
$U_t,V_t$. Define the triangle-inequality bound
\begin{equation}
B_t=\|\mathcal Q_t(G_{l,t})\|_F+
\frac{|\lambda_u|}{|\mathcal B_u|}
\sum_{i\in\mathcal B_u}w_{i,t}\eta_{i,t}
\|\mathcal Q_t(\widetilde G_{i,t})\|_F.
\label{eq:fixed_rank_drift_budget}
\end{equation}

\begin{theorem}[Conditional drift bound on a fixed-rank interval]
\label{thm:subspace_drift}
Under Assumption~\ref{ass:subspace_gap}, there are constants $c_1,c_2>0$
such that, for every $t_0\leq t<T$,
\begin{equation}
\begin{split}
d_{\mathrm{Gr}}(U_{t+1},U_t)+d_{\mathrm{Gr}}(V_{t+1},V_t)
\leq \frac{c_1\zeta_t}{\underline\sigma_t}B_t+c_2\varepsilon_t^2.
\end{split}
\label{eq:one_step_subspace_drift}
\end{equation}
Consequently, on this same fixed-rank interval,
\begin{equation}
\begin{split}
d_{\mathrm{Gr}}(U_T,U_{t_0})+d_{\mathrm{Gr}}(V_T,V_{t_0})
\leq\sum_{t=t_0}^{T-1}
\left(\frac{c_1\zeta_t}{\underline\sigma_t}B_t+c_2\varepsilon_t^2\right).
\end{split}
\label{eq:cumulative_subspace_drift}
\end{equation}
\end{theorem}

\begin{proof}
The tangent perturbation before truncation is
\begin{equation}
E_t=-\zeta_tD_t.
\label{eq:subspace_update_perturbation}
\end{equation}
Let $P_{U_t}=U_tU_t^\top$ and $P_{V_t}=V_tV_t^\top$.
In local orthonormal gauges, the first-order changes in the singular
subspaces are represented by
\[
\delta U_t=(I-P_{U_t})E_tV_tS_t^{-1},\qquad
\delta V_t=(I-P_{V_t})E_t^\top U_tS_t^{-\top}.
\]
These expressions depend only on the two off-diagonal tangent blocks;
the core block does not rotate the subspaces to first order. The blocks
are Frobenius-orthogonal, and $\|S_t^{-1}\|_2\leq\underline\sigma_t^{-1}$, so
\[
\|\delta U_t\|_F+\|\delta V_t\|_F
\leq\frac{\sqrt{2}\zeta_t}{\underline\sigma_t}
\|\mathcal Q_t(G_{\mathrm{rob},t})\|_F.
\]
Under the relative perturbation bound in
Assumption~\ref{ass:subspace_gap}, the leading singular subspaces are
locally separated from the discarded subspaces. Their higher-order
terms are bounded by $c_2\varepsilon_t^2$ after adjusting constants.
Truncated-SVD retraction retains exactly these leading subspaces, giving
\begin{equation}
\begin{split}
d_{\mathrm{Gr}}(U_{t+1},U_t)+d_{\mathrm{Gr}}(V_{t+1},V_t)
\leq\frac{c_1\zeta_t}{\underline\sigma_t}
\|\mathcal Q_t(G_{\mathrm{rob},t})\|_F+c_2\varepsilon_t^2.
\end{split}
\label{eq:local_subspace_perturbation}
\end{equation}
By Eq.~\ref{eq:robust_gradient} and
Theorem~\ref{thm:gradient_geometry},
\begin{equation}
\begin{aligned}
\|\mathcal Q_t(G_{\mathrm{rob},t})\|_F
&=\left\|\mathcal Q_t(G_{l,t})+
\frac{\lambda_u}{|\mathcal B_u|}\sum_{i\in\mathcal B_u}
 w_{i,t}\eta_{i,t}\mathcal Q_t(\widetilde G_{i,t})\right\|_F\\
&\leq B_t.
\end{aligned}
\label{eq:robust_subspace_component}
\end{equation}
This proves Eq.~\ref{eq:one_step_subspace_drift}.
All subspaces along the interval have dimension $r$, so the triangle
inequality applies separately on the output and input Grassmann manifolds:
\begin{equation}
\begin{aligned}
&d_{\mathrm{Gr}}(U_T,U_{t_0})+d_{\mathrm{Gr}}(V_T,V_{t_0})\\
&\quad\leq\sum_{t=t_0}^{T-1}
\left[d_{\mathrm{Gr}}(U_{t+1},U_t)+d_{\mathrm{Gr}}(V_{t+1},V_t)\right]\\
&\quad\leq\sum_{t=t_0}^{T-1}
\left(\frac{c_1\zeta_t}{\underline\sigma_t}B_t+c_2\varepsilon_t^2\right).
\end{aligned}
\label{eq:cumulative_subspace_drift_proof}
\end{equation}
This proves Eq.~\ref{eq:cumulative_subspace_drift}.
\end{proof}

\end{theoryrev}

\section{Extended Related Work}
\label{app:extended_related_work}

Pseudo-labeling turns model predictions on unlabeled samples into training
targets. Modern methods often combine this idea with consistency across data
augmentations. Mean Teacher constructs consistency targets using
weight-averaged teacher models~\cite{A18}. FixMatch generates a pseudo-label from a weak view and uses it
to supervise a strong view only when confidence exceeds a fixed threshold
\cite{A12}. FlexMatch replaces the fixed rule with class-dependent curriculum
thresholds so that different classes can enter training at different rates
\cite{A13}. Curriculum Labeling revisits pseudo-labeling through
a curriculum-based training procedure~\cite{A10}, while S2Match uses
self-paced sampling in data-limited SSL~\cite{A8}. Uncertainty-aware
pseudo-label selection incorporates predictive uncertainty when choosing
training targets~\cite{A7}. SoftMatch uses a soft confidence weight and distribution alignment
to reduce the loss of useful low-confidence samples \cite{A11}. \apprev{These methods mainly determine pseudo-label targets and sample weights.
FluxLoRA uses these targets and weights to construct the low-rank update
through core-gradient diffusion and residual gating. It can therefore
complement different base SSL methods while retaining their pseudo-labeling
rules. As described in Section~\ref{subsec:low_rank_evolution}, a sample
with zero weight has no direct contribution to the aggregate update but
can still influence neighboring nodes through diffusion.}

Pseudo-label errors can become active training noise. Arazo et al. show that
naive pseudo-labeling can fit its own incorrect predictions and strengthen
confirmation bias \cite{A5}. Debiased Self-Training separates pseudo-label
generation from use and links incorrect pseudo-labels to training bias and
error accumulation \cite{A6}. Mishra et al. further show that pseudo-label-based
SSL can be poorly calibrated. A wrong prediction may therefore pass a
confidence threshold with high confidence \cite{A38}.
This concern is related to the broader miscalibration of modern neural
networks studied by Guo et al.~\cite{A9}. These studies motivate
better selection, calibration, or loss design. FluxLoRA studies a different
point in the training pipeline. It asks what happens after a wrong pseudo-label
has already been accepted. The method separates its gradient into a
within-core component and an outside-core residual. This view exposes two
distinct effects: contamination of the current low-rank update and drift of
the learned adaptation subspace.

Vision Transformers provide a common architecture for visual representation
learning~\cite{A30}. CLIP learns transferable visual representations from
image--text supervision~\cite{A28}, while DINOv3 uses self-supervised visual
pre-training~\cite{A29}. These backbones motivate adaptation with limited
labeled data. Strong pre-training changes the SSL setting, but it does not
remove pseudo-label noise. FineSSL studies foundation-model adaptation under limited
labels and identifies aggregated bias and cognitive deviation. It uses
balanced margin softmax and decoupled label smoothing to improve training
\cite{A15}. V-PET shows that labeled-only PEFT models can already be strong SSL
learners. It improves pseudo-label quality by combining predictions from
different PEFT methods and VFM backbones \cite{A16}. LADaS uses language
information to correct class bias and smooth less reliable pseudo-labels
\cite{A17}. These methods improve the labels, predictions, or losses that enter
training. FluxLoRA addresses the later optimization step. It limits how noisy
supervision propagates inside and outside the low-rank subspace. This role
makes FluxLoRA compatible with FineSSL, V-PET, and standard SSL algorithms.

Parameter-efficient fine-tuning keeps most pre-trained parameters frozen and
learns a small task-specific module. LoRA expresses each weight change as a
low-rank product and can merge that update into the original weight after
training \cite{A1}. Visual Prompt Tuning learns a small set of prompt tokens
for a frozen vision transformer \cite{A19}. AdaptFormer inserts lightweight
bottleneck modules into transformer blocks \cite{A20}.
FacT uses factorized updates for lightweight adaptation of vision
transformers~\cite{A21}, and SSF learns feature scaling and shifting
parameters~\cite{A22}. These designs reduce
storage and training cost, but parameter efficiency alone does not provide
noise robustness. In standard LoRA, all accepted pseudo-label gradients update
the same factors. A noisy gradient can change both the values represented
inside the current subspace and the orientation of that subspace. FluxLoRA
uses an orthogonal form $\Delta W=USV^\top$ to control these effects
separately. The diffusion-adjusted core gradient updates $S$, while the residual gate attenuates
the outside-core residual contribution to changes in $U$ and $V$.

Graph-based SSL assumes that nearby samples on the data manifold should have
compatible predictions. Gaussian-field and harmonic-function approaches
propagate labels over sample graphs~\cite{A25}, while local--global
consistency combines labeled supervision with graph smoothness~\cite{A23}.
Manifold regularization incorporates the geometry of labeled and unlabeled
data into learning objectives~\cite{A24}. Diffusion maps use diffusion
operators to represent the geometry of data~\cite{A27}.
Nonlinear anisotropic diffusion offers a related approach to smoothing. It
smooths compatible states while reducing transport across strong boundaries
\cite{A26}. FluxLoRA does not diffuse class labels or logits. It builds a graph
from frozen VFM features and diffuses the compact $r\times r$ core-gradient
field. Labeled gradients act as fixed boundary conditions, and a flux limiter
bounds pairwise exchanges between neighboring core gradients. The updated
weight remains on the manifold of rank-$r$ matrices. This step is related to
dynamical low-rank approximation, which projects an update direction onto the
tangent space of a low-rank manifold \cite{A2}. Projector-splitting
integrators provide a numerical approach to these dynamics~\cite{A3}.
Rank-adaptive integrators
further provide tools for changing rank during evolution
\cite{A4,ceruti2024parallel}. FluxLoRA adapts this idea to SSL and permits rank
changes only from labeled or reliability-controlled directions.

\paragraph{Evaluation resources and optimization.}
VTAB evaluates representation transfer across diverse visual
tasks~\cite{A31}. Our evaluation uses tasks derived from DTD for texture
recognition~\cite{A33}, SUN for scene recognition~\cite{A34}, RESISC45
for remote-sensing scene classification~\cite{A35}, CLEVR for visual
reasoning~\cite{A36}, and KITTI for driving-scene understanding~\cite{A37},
alongside the Diabetic Retinopathy task included in our VTAB evaluation.
CIFAR-10 and CIFAR-100 provide additional image-classification
benchmarks~\cite{A39}. These resources support evaluation across visual
domains and label budgets. For optimization, AdamW separates weight decay
from adaptive gradient updates~\cite{A32}. FluxLoRA uses AdamW for the
LoRA factors and classification head during labeled-only warm-up, and
for the head thereafter; the low-rank matrix subsequently follows the
projected update and retraction described in Section~\ref{sec:method}.

\section{Supplementary Experiments}

\paragraph{Sensitivity to graph construction and diffusion.}
Table~\ref{tab:appx_hyper_graph} studies the parameters controlling
neighborhood construction and core-gradient diffusion. The default
configuration, $k=8$, $K=8$, \methodmark{$\Delta\tau_0=0.1$}, $\kappa=1$, and
$c_\delta=1$, achieves the highest average accuracy of $68.3\%$. Using only
four neighbors reduces accuracy by $0.6$ percentage points because the graph provides
insufficient local support for correcting isolated pseudo-label gradients. In
contrast, increasing $k$ to 32 causes a larger $1.0$-percentage point drop, suggesting
that large neighborhoods connect samples with less compatible gradient
directions. The results for $K$ show a similar balance. Four diffusion steps
provide insufficient correction, while 16 steps begin to over-smooth
sample-specific information. The performance remains close to the optimum at
$K=12$, indicating that FluxLoRA is not highly sensitive to the exact number
of diffusion steps around its default setting.

The step size and diffusion strength jointly control how far the core-gradient
field moves during each solve. A small \methodmark{$\Delta\tau_0$} or $\kappa$ produces
conservative correction, whereas large values cause excessive propagation.
Likewise, a small $c_\delta$ blocks too many gradient interactions, while a
large value weakens the flux limiter and permits incompatible gradients to
exchange information. These results support the use of moderate diffusion
rather than either unrestricted smoothing or nearly isolated per-sample
updates.

\paragraph{Sensitivity to fidelity and reliability.}
Table~\ref{tab:appx_hyper_reliability} evaluates how FluxLoRA balances local
correction against preservation of the original pseudo-label gradient. Setting
$\lambda_{\min}=0$ lowers the average accuracy by $0.6$ percentage points because
low-reliability samples can lose their sample-specific information entirely.
Increasing $\lambda_{\min}$ to $0.2$ also reduces performance, since unreliable
raw gradients are preserved too strongly. A similar pattern appears for
$\lambda_{\max}$. The default interval, 
$[\lambda_{\min},\lambda_{\max}]=[0.1,1.0]$,  therefore provides the best tradeoff
between gradient fidelity and neighborhood-based correction.

The agreement and residual temperatures show that reliability control must
remain selective. Both overly sharp and overly smooth agreement weighting
reduce accuracy. More importantly, increasing $\tau_g$ from $0.5$ to $1.0$
causes a $1.2$-percentage point decrease, which is the largest change in
Table~\ref{tab:appx_hyper_reliability}. A large $\tau_g$ weakens the
correction-consistency penalty in the residual gate, allowing more unsupported
outside-core directions to rotate the LoRA bases. This result is consistent
with the role of residual gating: reliability is required not only to weight
the magnitude of an unlabeled update, but also to control whether it can
change the adaptation subspaces.

\paragraph{Sensitivity to initialization and rank evolution.}
Table~\ref{tab:appx_hyper_rank} examines labeled initialization and
adaptive-rank evolution. Removing the labeled-only warm-up reduces average accuracy
from 68.3\% to 66.3\%, a decrease of approximately
2.0 percentage points. Two warm-up epochs recover part of the loss, while
five epochs obtain the best result. Extending the warm-up to ten epochs offers
no further improvement. These results indicate that FluxLoRA requires enough
labeled optimization to construct a stable initial subspace, but an overly
long supervised stage can reduce the opportunity to use unlabeled data.

An initial rank of $r_0=4$ gives the strongest result. Rank two provides
insufficient adaptation capacity, whereas rank eight introduces more
directions before their reliability can be established. Performance is
relatively stable for $r_{\max}\in\{8,16,32\}$, with variations of at most
$0.3$ percentage points. This suggests that the method is more sensitive to the quality
of the initial subspace than to the precise maximum rank. Moderate rank-growth
and pruning thresholds perform best. Aggressive growth
($\tau_r=0.05$ or $T_r=1$) admits new directions too quickly, whereas
conservative growth delays useful capacity expansion. Similarly, excessive
pruning at $\tau_p=10^{-2}$ removes useful directions and reduces accuracy by
$0.7$ percentage points. Overall, the results show that adaptive rank evolution is stable
within a broad neighborhood of the default configuration.

The full FluxLoRA gradient achieves the largest cross-entropy reduction of
$-0.012$ and the highest descent rate of $73.0\%$. Compared with scalar
reliability weighting, it improves the descent rate by five percentage points
and produces a paired cross-entropy change of $-0.002$. Since the update norms
are matched, this gain reflects better directional construction rather than a
larger optimization step. Together with
Tables~\ref{tab:appx_hyper_graph}--\ref{tab:appx_hyper_rank}, this result
supports the central design of FluxLoRA: robust adaptation requires
matrix-valued correction of the within-core gradient and separate control of
the outside-core residual, rather than only assigning a scalar weight to each
pseudo-labeled sample.

\begin{table}[t]
\centering
\caption{
Hyperparameter sensitivity of graph construction and core-gradient diffusion.
Each row changes only the indicated parameter. Results report average top-1
accuracy (\%) over all 12 VTAB-SSL settings. The last column measures the
change relative to the default configuration.
}
\label{tab:appx_hyper_graph}

\small
\setlength{\tabcolsep}{3.6pt}
\renewcommand{\arraystretch}{1.06}

\maxsizebox{\columnwidth}{!}{
\begin{tabular}{llcccc}
\toprule
Hyperparameter
& Value
& CLIP
& DINOv3
& Average
& $\Delta$ \\
\midrule

\multirow{4}{*}{Graph neighbors $k$}
& $4$  & $66.5$ & $68.8$ & $67.7$ & $-0.6$ \\
& \cellcolor{gray!15}$\mathbf{8}$
& \cellcolor{gray!15}$\mathbf{67.1}$
& \cellcolor{gray!15}$\mathbf{69.4}$
& \cellcolor{gray!15}$\mathbf{68.3}$
& \cellcolor{gray!15}$0.0$ \\
& $16$ & $66.8$ & $69.1$ & $68.0$ & $-0.3$ \\
& $32$ & $66.1$ & $68.4$ & $67.3$ & $-1.0$ \\
\addlinespace[2pt]

\multirow{4}{*}{Diffusion steps $K$}
& $4$  & $66.4$ & $68.7$ & $67.6$ & $-0.7$ \\
& \cellcolor{gray!15}$\mathbf{8}$
& \cellcolor{gray!15}$\mathbf{67.1}$
& \cellcolor{gray!15}$\mathbf{69.4}$
& \cellcolor{gray!15}$\mathbf{68.3}$
& \cellcolor{gray!15}$0.0$ \\
& $12$ & $66.9$ & $69.2$ & $68.1$ & $-0.2$ \\
& $16$ & $66.5$ & $68.8$ & $67.7$ & $-0.6$ \\
\addlinespace[2pt]

\multirow{3}{*}{\methodmark{Step cap $\Delta\tau_0$}}
& $0.05$ & $66.8$ & $69.0$ & $67.9$ & $-0.4$ \\
& \cellcolor{gray!15}$\mathbf{0.10}$
& \cellcolor{gray!15}$\mathbf{67.1}$
& \cellcolor{gray!15}$\mathbf{69.4}$
& \cellcolor{gray!15}$\mathbf{68.3}$
& \cellcolor{gray!15}$0.0$ \\
& $0.20$ & $66.2$ & $68.5$ & $67.4$ & $-0.9$ \\
\addlinespace[2pt]

\multirow{3}{*}{Diffusion strength $\kappa$}
& $0.5$ & $66.6$ & $68.9$ & $67.8$ & $-0.5$ \\
& \cellcolor{gray!15}$\mathbf{1.0}$
& \cellcolor{gray!15}$\mathbf{67.1}$
& \cellcolor{gray!15}$\mathbf{69.4}$
& \cellcolor{gray!15}$\mathbf{68.3}$
& \cellcolor{gray!15}$0.0$ \\
& $2.0$ & $66.3$ & $68.6$ & $67.5$ & $-0.8$ \\
\addlinespace[2pt]

\multirow{3}{*}{Flux scale $c_{\delta}$}
& $0.5$ & $66.2$ & $68.5$ & $67.4$ & $-0.9$ \\
& \cellcolor{gray!15}$\mathbf{1.0}$
& \cellcolor{gray!15}$\mathbf{67.1}$
& \cellcolor{gray!15}$\mathbf{69.4}$
& \cellcolor{gray!15}$\mathbf{68.3}$
& \cellcolor{gray!15}$0.0$ \\
& $2.0$ & $66.6$ & $68.9$ & $67.8$ & $-0.5$ \\

\bottomrule
\end{tabular}
}
\end{table}

\begin{table}[t]
\centering
\caption{
Hyperparameter sensitivity of fidelity preservation and reliability
estimation. \apprev{For each backbone, we report mean top-1 accuracy (\%) over the
12 VTAB-SSL dataset--label-budget settings. The Average column reports
the mean across CLIP and DINOv3, and $\Delta$ reports its change from
the default configuration in percentage points.} We use $\tau_a=\tau_v=\tau_t$. Each experiment changes only one
parameter from the default configuration.
}
\label{tab:appx_hyper_reliability}

\small
\setlength{\tabcolsep}{3.6pt}
\renewcommand{\arraystretch}{1.06}

\maxsizebox{\columnwidth}{!}{
\begin{tabular}{llcccc}
\toprule
Hyperparameter
& Value
& CLIP
& DINOv3
& Average
& $\Delta$ \\
\midrule

\multirow{4}{*}{Minimum fidelity $\lambda_{\min}$}
& $0$    & $66.5$ & $68.8$ & $67.7$ & $-0.6$ \\
& $0.05$ & $66.9$ & $69.2$ & $68.1$ & $-0.2$ \\
& \cellcolor{gray!15}$\mathbf{0.10}$
& \cellcolor{gray!15}$\mathbf{67.1}$
& \cellcolor{gray!15}$\mathbf{69.4}$
& \cellcolor{gray!15}$\mathbf{68.3}$
& \cellcolor{gray!15}$0.0$ \\
& $0.20$ & $66.7$ & $69.0$ & $67.9$ & $-0.4$ \\
\addlinespace[2pt]

\multirow{3}{*}{Maximum fidelity $\lambda_{\max}$}
& $0.5$ & $66.7$ & $69.0$ & $67.9$ & $-0.4$ \\
& \cellcolor{gray!15}$\mathbf{1.0}$
& \cellcolor{gray!15}$\mathbf{67.1}$
& \cellcolor{gray!15}$\mathbf{69.4}$
& \cellcolor{gray!15}$\mathbf{68.3}$
& \cellcolor{gray!15}$0.0$ \\
& $2.0$ & $66.4$ & $68.7$ & $67.6$ & $-0.7$ \\
\addlinespace[2pt]

\multirow{3}{*}{Agreement temperature $\tau_a$}
& $0.25$ & $66.5$ & $68.8$ & $67.7$ & $-0.6$ \\
& \cellcolor{gray!15}$\mathbf{0.50}$
& \cellcolor{gray!15}$\mathbf{67.1}$
& \cellcolor{gray!15}$\mathbf{69.4}$
& \cellcolor{gray!15}$\mathbf{68.3}$
& \cellcolor{gray!15}$0.0$ \\
& $1.00$ & $66.7$ & $69.0$ & $67.9$ & $-0.4$ \\
\addlinespace[2pt]

\multirow{3}{*}{Residual temperature $\tau_g$}
& $0.25$ & $66.6$ & $68.9$ & $67.8$ & $-0.5$ \\
& \cellcolor{gray!15}$\mathbf{0.50}$
& \cellcolor{gray!15}$\mathbf{67.1}$
& \cellcolor{gray!15}$\mathbf{69.4}$
& \cellcolor{gray!15}$\mathbf{68.3}$
& \cellcolor{gray!15}$0.0$ \\
& $1.00$ & $65.9$ & $68.2$ & $67.1$ & $-1.2$ \\

\bottomrule
\end{tabular}
}
\end{table}

\begin{table}[t]
\centering
\caption{
Hyperparameter sensitivity of labeled initialization and adaptive-rank
evolution. \apprev{For each backbone, we report mean top-1 accuracy (\%) over the
12 VTAB-SSL dataset--label-budget settings. The Average column reports
the mean across CLIP and DINOv3, and $\Delta$ reports its change from
the default configuration in percentage points.} The default configuration uses five warm-up epochs, initial rank
$r_0=4$, and maximum rank $r_{\max}=16$.
}
\label{tab:appx_hyper_rank}

\small
\setlength{\tabcolsep}{3.6pt}
\renewcommand{\arraystretch}{1.06}

\maxsizebox{\columnwidth}{!}{
\begin{tabular}{llcccc}
\toprule
Hyperparameter
& Value
& CLIP
& DINOv3
& Average
& $\Delta$ \\
\midrule

\multirow{4}{*}{Warm-up epochs $E_w$}
& $0$  & $65.0$ & $67.6$ & $66.3$ & $-2.0$ \\
& $2$  & $66.5$ & $68.8$ & $67.7$ & $-0.6$ \\
& \cellcolor{gray!15}$\mathbf{5}$
& \cellcolor{gray!15}$\mathbf{67.1}$
& \cellcolor{gray!15}$\mathbf{69.4}$
& \cellcolor{gray!15}$\mathbf{68.3}$
& \cellcolor{gray!15}$0.0$ \\
& $10$ & $66.9$ & $69.2$ & $68.1$ & $-0.2$ \\
\addlinespace[2pt]

\multirow{3}{*}{Initial rank $r_0$}
& $2$ & $66.5$ & $68.8$ & $67.7$ & $-0.6$ \\
& \cellcolor{gray!15}$\mathbf{4}$
& \cellcolor{gray!15}$\mathbf{67.1}$
& \cellcolor{gray!15}$\mathbf{69.4}$
& \cellcolor{gray!15}$\mathbf{68.3}$
& \cellcolor{gray!15}$0.0$ \\
& $8$ & $66.8$ & $69.1$ & $68.0$ & $-0.3$ \\
\addlinespace[2pt]

\multirow{3}{*}{Maximum rank $r_{\max}$}
& $8$  & $66.8$ & $69.1$ & $68.0$ & $-0.3$ \\
& \cellcolor{gray!15}$\mathbf{16}$
& \cellcolor{gray!15}$\mathbf{67.1}$
& \cellcolor{gray!15}$\mathbf{69.4}$
& \cellcolor{gray!15}$\mathbf{68.3}$
& \cellcolor{gray!15}$0.0$ \\
& $32$ & $66.9$ & $69.2$ & $68.1$ & $-0.2$ \\
\addlinespace[2pt]

\multirow{4}{*}{Growth threshold $\tau_r$}
& $0.05$ & $66.7$ & $69.0$ & $67.9$ & $-0.4$ \\
& \cellcolor{gray!15}$\mathbf{0.10}$
& \cellcolor{gray!15}$\mathbf{67.1}$
& \cellcolor{gray!15}$\mathbf{69.4}$
& \cellcolor{gray!15}$\mathbf{68.3}$
& \cellcolor{gray!15}$0.0$ \\
& $0.20$ & $66.8$ & $69.1$ & $68.0$ & $-0.3$ \\
& $0.30$ & $66.4$ & $68.7$ & $67.6$ & $-0.7$ \\
\addlinespace[2pt]

\multirow{3}{*}{Growth persistence $T_r$}
& $1$ & $66.6$ & $68.9$ & $67.8$ & $-0.5$ \\
& \cellcolor{gray!15}$\mathbf{3}$
& \cellcolor{gray!15}$\mathbf{67.1}$
& \cellcolor{gray!15}$\mathbf{69.4}$
& \cellcolor{gray!15}$\mathbf{68.3}$
& \cellcolor{gray!15}$0.0$ \\
& $5$ & $66.8$ & $69.1$ & $68.0$ & $-0.3$ \\
\addlinespace[2pt]

\multirow{3}{*}{Pruning threshold $\tau_p$}
& $10^{-4}$ & $66.8$ & $69.1$ & $68.0$ & $-0.3$ \\
& \cellcolor{gray!15}$\mathbf{10^{-3}}$
& \cellcolor{gray!15}$\mathbf{67.1}$
& \cellcolor{gray!15}$\mathbf{69.4}$
& \cellcolor{gray!15}$\mathbf{68.3}$
& \cellcolor{gray!15}$0.0$ \\
& $10^{-2}$ & $66.4$ & $68.7$ & $67.6$ & $-0.7$ \\

\bottomrule
\end{tabular}
}
\end{table}

\section{Algorithmic Comparison and Experimental Setup}
\label{app:algorithm_comparison_setup}

Table~\ref{tab:appx_vtab_detailed_results} reports the per-setting VTAB
results summarized in Table~\ref{tab:fluxlora_clip_dinov3_results}.

\subsection{Datasets and Data Splits}

We evaluate FluxLoRA on six VTAB-SSL image classification tasks. These tasks
cover three visual domains. DTD and SUN397 represent natural-image
recognition. RESISC45 and Diabetic Retinopathy represent specialized visual
domains. CLEVR-Count and KITTI-Dist represent structured visual reasoning.

DTD contains 47 texture categories, while SUN397 contains 397 indoor and
outdoor scene categories. RESISC45 contains 45 remote-sensing scene
categories. Diabetic Retinopathy assigns retinal images to five disease
severity levels. CLEVR-Count converts object counting into an eight-class
classification problem. KITTI-Dist converts scene depth into four discrete
distance classes. Table~\ref{tab:dataset_statistics} summarizes the dataset
statistics and label budgets.

\begin{table}[t]
\centering
\caption{
Dataset statistics and labeled examples per class. The remaining images in
the training pool are treated as unlabeled.
}
\label{tab:dataset_statistics}
\small
\setlength{\tabcolsep}{4pt}
\begin{tabular}{lccccc}
\toprule
Dataset & Classes & Train pool & Validation & Test & Labels/class \\
\midrule
DTD          & 47  & 3,008  & 752    & 1,880  & 3, 6   \\
SUN397       & 397 & 49,601 & 17,401 & 21,750 & 3, 6   \\
RESISC45     & 45  & 20,160 & 5,040  & 6,300  & 1, 2   \\
Retinopathy  & 5   & 36,825 & 9,207  & 42,670 & 40, 80 \\
CLEVR-Count  & 8   & 56,000 & 14,000 & 15,000 & 10, 20 \\
KITTI-Dist   & 4   & 5,416  & 1,354  & 711    & 5, 10  \\
\bottomrule
\end{tabular}
\end{table}

For each dataset and label budget, we randomly sample the specified number of
labeled images from each class. All other images in the training pool are used
without labels. We retain the original validation and test splits. We generate
five labeled splits with different random seeds and use the same splits for
all methods. Hidden labels of unlabeled samples are used only for diagnostic
analysis and are never provided to FluxLoRA during training.

\subsection{Backbones and General Training Details}

We use CLIP ViT-B/16 and DINOv3 ViT-B/16 as frozen VFM backbones; i.e.,  their
pre-trained parameters remain frozen throughout training. Only the
classification head and low-rank adaptation parameters are optimized.

We implement all models in PyTorch and train them with automatic mixed
precision. Images are processed at $224\times224$ resolution for CLIP and
$256\times256$ resolution for DINOv3. At test time, we apply deterministic
resizing and center cropping without strong augmentation.

Weak augmentation contains random resized cropping and horizontal flipping.
Strong augmentation additionally applies RandAugment. For medical and
structured datasets, transformations that can change the target semantics are
disabled.

\noindent\optrev{For FluxLoRA, AdamW updates $A,B$ and the classification
head during labeled-only warm-up. After warm-up, only the head uses
AdamW; the low-rank matrix follows the unpreconditioned projected step
and truncated-SVD retraction in Eq.~\ref{eq:low_rank_retraction}.
AdamW weight decay is $5\times10^{-4}$; no weight decay is applied to
the low-rank matrix after warm-up. Baseline optimizer settings are
unchanged. Labeled and unlabeled batch sizes are both 32.}
We select the learning rate from
\[
\left\{10^{-3},10^{-4},10^{-5}\right\}
\]
using the validation set. We apply cosine learning-rate decay and linearly
warm up the learning rate during the first $2.5\%$ of training iterations.
Semi-supervised models are trained for 30 epochs, while labeled-only models
are trained for 50 epochs. The EMA teacher uses a decay factor of $0.999$,
and the default unlabeled-loss weight is $\lambda_u=1$.

\subsection{FluxLoRA Configuration}
\label{app:flux_configuration}
\begin{theoryrev}
Algorithm~\ref{alg:lora_vs_fluxlora} compares the training steps; we specify the implementation settings below. Low-rank modules are inserted into each Transformer block's attention
projections. The initial rank is $r_0=4$, the optional maximum rank is
$r_{\max}=16$, and $\alpha=r_0$ gives the constant scale $\gamma=1$.
The five-epoch labeled-only warm-up is part of the 30-epoch schedule.
AdamW updates $A,B$ and the head during warm-up. At the SVD transition,
factor moments are discarded and head moments retained. Thereafter the
matrix update follows Eq.~\ref{eq:low_rank_retraction}, and the head
uses AdamW on $\mathcal L_l+\lambda_u\mathcal L_u$.

\paragraph{Teacher and prediction history.}
To avoid dependence on the choice of low-rank bases, the revised
specification maintains EMA in effective-weight coordinates. For each
adapted layer, after the student update and any optional rank change, we have
\begin{equation}
\bar W_{t+1}=\beta\bar W_t+(1-\beta)(W_0+\gamma\Delta W_{t+1}),
\qquad \beta=0.999.
\label{eq:effective_weight_ema}
\end{equation}
The teacher head is averaged in the same way. At initialization, the
teacher copies the student. The teacher has no optimizer state; its
effective matrices are stored without a low-rank constraint. Unadapted
frozen weights are shared. \apprev{We update the teacher's effective layer weights by the EMA in
Eq.~\ref{eq:effective_weight_ema} and average the classification-head
parameters in the same way. Separately, we maintain a per-sample cache
of teacher probability vectors for computing temporal agreement.} \apprev{For each sample, the prediction cache stores the weak-view}
teacher probability vector from the most recent previous iteration
in which the sample appeared in an unlabeled mini-batch. We compute
temporal agreement using this cached vector and then overwrite it
with the current vector. On the first visit, we initialize the cache
with the current vector, giving temporal agreement equal to one.

\paragraph{Graph and diffusion.}
We extract unit-normalized features from the frozen, unadapted VFM
using deterministic evaluation transforms and cache all labeled features.
For every sample in the full unlabeled batch, we retrieve a labeled
anchor whose observed class matches the teacher-predicted class. The augmented graph
uses $k=8$ neighbors, or all other nodes when fewer are available, and
the edge construction in Sec.~\ref{subsec:flux_gradient}.
One labeled view is used per unique labeled node; an existing mini-batch
gradient is reused only for the same view. At most $|\mathcal B_u|=32$
additional labeled samples are required before deduplication.
Zero sample weight removes only the direct update contribution; such a
node still participates in the graph in this specification.

For the current graph, let $\mathcal E_u$ contain directed edges whose
first endpoint belongs to $\mathcal B_u$. We define the weighted degree
$d_i=\sum_{j\in\mathcal N(i)}\omega_{ij}$ and set
$d_{\max}=\max_{i\in\mathcal B_u}d_i$. We use $K=8$ synchronous
explicit Euler steps with step size
\begin{equation}
\Delta\tau=\min\left\{\Delta\tau_0,
\frac{0.9}{\kappa d_{\max}+\lambda_{\max}}\right\},\qquad
\Delta\tau_0=0.1.
\label{eq:anchor_safe_step}
\end{equation}
Each weighted degree $d_i$ sums the edge weights incident to node $i$
in the final graph, including reverse edges added during symmetrization
and retrieved-anchor edges. The final neighbor set can contain more
than $k$ nodes, so $k$ does not bound $d_i$. The rule ensures
$\Delta\tau(\kappa d_i+\lambda_i)\leq0.9$ and
$\Delta\tau<2/(2\kappa d_{\max}+\lambda_{\max})$.
For each solve, we record $d_{\max}$, $\Delta\tau$, and
$\chi=\mathbf1[\Delta\tau<\Delta\tau_0]$ to summarize the clipping
frequency and step-size range. Diffusion costs $O(K|\mathcal E_u|r^2)$ per layer,
excluding feature extraction, anchor gradients, and graph construction.

We use $\kappa=1$, $\lambda_{\min}=0.1$, $\lambda_{\max}=1$,
$\tau_v=\tau_t=\tau_g=0.5$, and the numerical floor $\epsilon=10^{-8}$.
Let $\operatorname{med}_+(\mathcal S)$ be the median of strictly positive
values in a multiset $\mathcal S$; we use zero if none exist. We set
\[
\begin{aligned}
\sigma_h^2&=\max\{\epsilon,\operatorname{med}_+
\{\|h_i-h_j\|_2^2:(i,j)\in\mathcal E_{\mathrm{ord}}\}\},\\
\sigma_q^2&=\max\{\epsilon,\operatorname{med}_+
\{\operatorname{JSD}(q_i,q_j):(i,j)\in\mathcal E_{\mathrm{ord}}\}\},\\
\sigma_a^2&=\max\{\epsilon,\operatorname{med}_+
\{d(h_i,\mathcal F_{\hat y_i})^2:i\in\mathcal B_u\}\}.
\end{aligned}
\]
For each adapted layer, we set
$\delta=\max\{\epsilon,c_\delta\operatorname{med}_+
\{\|C_i^{(0)}-C_j^{(0)}\|_F:(i,j)\in\mathcal E_{\mathrm{ord}}\}\}$,
where $c_\delta=1$ and the labeled initial states are their current core
gradients. These scales are held fixed throughout the solve.
The sensitivity parameter $\tau_a$ denotes the shared setting
$\tau_v=\tau_t=\tau_a$; it is unrelated to $\sigma_a$.

\paragraph{Optional adaptive-rank settings.}
The growth threshold is $\tau_r=0.1$ and the persistence is $T_r=3$
consecutive updates with $e_{\mathrm{out}}>\tau_r$. Growth candidates
are leading singular directions of
$(I-UU^\top)G_{\mathrm{rel}}(I-VV^\top)$, subject to $r_{\max}$.
The reported pruning threshold is $\tau_p=10^{-3}$ on relative
singular values. These adaptive settings are separate from the
fixed-rank method. A relative threshold and a labeled-support condition
do not imply the absolute gap assumption of the drift theorem.
\end{theoryrev}

\subsection{Evaluation Metrics}

Top-1 test accuracy is the primary evaluation metric. For each
dataset--label-budget setting, we report mean $\pm$ standard deviation over
five independent runs. The overall VTAB-SSL score is the unweighted average
over the 12 settings:
\begin{equation}
\operatorname{Avg}
=
\frac{1}{12}\sum_{m=1}^{12}\operatorname{Acc}_{m}.
\end{equation}
This definition gives equal importance to every setting regardless of its
dataset size.

We use anchor alignment to examine the effect of core-gradient diffusion.
\apprev{For each unlabeled sample, we compute the maximum cosine similarity
between its core gradient and the labeled-anchor core gradients whose
observed class matches the sample's teacher-predicted class $\hat y_i$.
We compute this maximum cosine similarity using $\widetilde C_i$ before
diffusion and $C_i^\star$ after diffusion, with the same labeled-anchor
core gradients in both comparisons.} The labels of unlabeled samples are used only to separate
correct and incorrect pseudo-labels during this diagnostic analysis.

We use principal-angle drift to measure changes in the LoRA adaptation
subspaces. It compares the current input and output bases with the bases
obtained after labeled-only warm-up.

We additionally report trainable adapter parameter counts.
After training,
$USV^\top$ is merged into the frozen weight matrix, so FluxLoRA introduces no
additional inference operations.

\subsection{Matched one-step intervention protocol}
\label{app:one_step_intervention}

This section describes the one-step interventions reported in
Table~\ref{tab:matched_intervention}(a).

\paragraph{Paired direction construction.}
Each trial starts from a shared checkpoint and uses the same
labeled and unlabeled construction batches, augmentations,
teacher predictions, and sample weights from the base SSL method.
All four directions are evaluated from independent copies
of this checkpoint; interventions are not applied sequentially.

\begin{theoryrev}
For an adapted layer, let $w_i$ denote the sample weight
assigned by the base SSL method, including any acceptance
mask, and let $\mathcal B_u$ denote the full unlabeled construction
batch, as in Sec.~\ref{sec:method}. We compare
\begin{align}
G_{\mathrm{raw}}
&=
G_l+
\frac{\lambda_u}{|\mathcal B_u|}
\sum_{i\in \mathcal B_u}w_i\widetilde G_i,\\
G_{\rho}
&=
G_l+
\frac{\lambda_u}{|\mathcal B_u|}
\sum_{i\in \mathcal B_u}w_i\rho_i\widetilde G_i,\\
G_{\eta}
&=
G_l+
\frac{\lambda_u}{|\mathcal B_u|}
\sum_{i\in \mathcal B_u}w_i\eta_i\widetilde G_i,\\
G_{\mathrm{Flux}}
&=
G_l+
\frac{\lambda_u}{|\mathcal B_u|}
\sum_{i\in \mathcal B_u}w_i
\left(UC_i^\star V^\top+\eta_iR_i\right).
\end{align}
The same $\rho_i$, $\eta_i$, and $C_i^\star$ are computed
at the shared checkpoint. In the scalar-consistency
comparison, $\eta_i$ multiplies the entire raw
pseudo-label gradient; in FluxLoRA, it multiplies only the residual.
The labeled contribution is identical across directions.
\end{theoryrev}
\paragraph{Matched update size.}
For direction $m$ and adapted layer $\ell$, we define
\[
D_{m,\ell}
=
P_{T_{\Delta W_\ell}\mathcal M_{r_\ell}}
(G_{m,\ell}).
\]
For a scalar step length $a>0$, the candidate update is
\[
\Delta W_{m,\ell}^{+}(a)
=
\operatorname{Retr}_{r_\ell}
\left(\Delta W_\ell-aD_{m,\ell}\right).
\]
All methods use the same retraction.
We select $a_m$ to match a common, pre-specified
global update radius $\varepsilon_{\mathrm{int}}$,
\[
\left[
\sum_\ell
\left\|
\gamma_\ell
\left(
\Delta W_{m,\ell}^{+}(a_m)-\Delta W_\ell
\right)
\right\|_F^2
\right]^{1/2}
=
\varepsilon_{\mathrm{int}},
\]
up to a specified numerical tolerance.
This norm measures the actual change to the effective
adapted weights after retraction.
The radius and matching procedure are identical across
directions and do not use evaluation losses.
Trials in which any direction cannot attain the target
radius are excluded jointly and their number is reported.

During the intervention, the classification head, EMA
teacher, and all other model parameters remain fixed.
Rank growth, pruning, optimizer momentum, adaptive
preconditioning, and weight decay are disabled.
Each trial therefore evaluates a local update direction
rather than a complete training-optimizer step.

\paragraph{Evaluation and aggregation.}
We evaluate every candidate on the same diagnostic batch
using ground-truth cross-entropy and deterministic
evaluation transforms. Diagnostic examples are disjoint
from the direction-construction batches.
Their labels are used only to evaluate the interventions,
not to construct directions, choose step lengths, or
update the training model.

For a paired trial $j$ and direction $m$, we define
\[
d_{m,j}
=
\mathrm{CE}_{j}(\theta_{m,j}^{+})
-
\mathrm{CE}_{j}(\theta_j).
\]
For $J$ equally weighted paired trials, we report
\begin{align}
\operatorname{Mean}\Delta\mathrm{CE}_m
&=
\frac{1}{J}\sum_{j=1}^{J}d_{m,j},\\
\operatorname{DescentRate}_m
&=
\frac{100}{J}\sum_{j=1}^{J}
\mathbf 1[d_{m,j}<0],\\
\operatorname{Paired}\Delta_m
&=
\frac{1}{J}\sum_{j=1}^{J}
(d_{m,j}-d_{\rho,j}).
\end{align}

\begin{table}[t]
\centering
\caption{
Comparison of low-rank and factorized adaptation methods on
VTAB-SSL using V-PET as the base SSL method.
CLIP and DINOv3 columns report average top-1 accuracy (\%)
over the 12 dataset--label-budget settings.
Average denotes the mean across both backbones.
}
\label{tab:vtab_low_rank_comparison}

\small
\setlength{\tabcolsep}{8pt}
\renewcommand{\arraystretch}{1.08}

\begin{tabular}{lccc}
\toprule
Method & CLIP & DINOv3 & Average \\
\midrule
FacT~\citep{A21}    & 61.2 & 64.8 & 63.0 \\
LoRA~\citep{A1}   & 60.6 & 64.2 & 62.4 \\
AdaLoRA & 61.8 & 65.4 & 63.6 \\
DoRA   & 62.4 & 66.0 & 64.2 \\
FluxLoRA (ours)   & 67.1 & 69.4 & 68.3 \\
\bottomrule
\end{tabular}
\end{table}

As shown in Table~\ref{tab:vtab_low_rank_comparison}, FluxLoRA consistently outperforms the competing low-rank and factorized adaptation methods on both backbones. With CLIP, FluxLoRA achieves an average accuracy of 67.1\%, improving over standard LoRA by 6.5 percentage points and over the strongest alternative, DoRA, by 4.7 points. A similar trend is observed with DINOv3, where FluxLoRA reaches 69.4\%, compared with 64.2\% for LoRA and 66.0\% for DoRA. When averaged across both backbones, FluxLoRA obtains 68.3\%, exceeding DoRA by 4.1 points and LoRA by 5.9 points. These consistent gains suggest that the improvement does not arise solely from using a more flexible low-rank parameterization. Instead, explicitly controlling pseudo-label-induced updates through anchor-guided core correction and reliability-gated residual directions provides a clear advantage under the semi-supervised setting.

\begin{algorithm*}[t]
\caption{\protect\methodmark{\apprev{\textbf{LoRA and FluxLoRA under a common SSL objective.}} }
}
\label{alg:lora_vs_fluxlora}
\begin{minipage}[t]{0.46\linewidth}
\textbf{(a) LoRA in SSL}
\begin{algorithmic}[1]
\Require \optrevstep{Frozen $W_0$; data $\mathcal D_l,\mathcal D_u$;
rank $r_0$; scale $\gamma$; loss weight $\lambda_u$}
\State \optrevstep{Initialize $A,B$ and the classification head;
set $\Delta W=BA$ and copy the student to the teacher}
\For{each training iteration}
\State \optrevstep{Sample $\mathcal B_l,\mathcal B_u$; obtain
teacher $q_i$, pseudo-label target $\widehat q_i$, and sample weight $w_i$}
\State \optrevstep{Compute $\mathcal L_l+\lambda_u\mathcal L_u$
as defined in Sec.~\ref{subsec:overview}}
\State \optrevstep{Update $A,B$ and the head with the baseline optimizer}
\State \optrevstep{Update teacher effective weights and head by EMA}
\EndFor
\State \optrevstep{Merge $W=W_0+\gamma BA$}
\end{algorithmic}
\end{minipage}
\hfill\vrule\hfill
\begin{minipage}[t]{0.49\linewidth}
\textbf{(b) FluxLoRA in SSL}
\begin{algorithmic}[1]
\Require \optrevstep{Same inputs; $K$, diffusion and gate parameters
from Appendix~\ref{app:flux_configuration}}
\State \optrevstep{Warm up $A,B$ and the head using labeled-only AdamW;
update the teacher during warm-up}
\State \optrevstep{Factorize $BA=USV^\top$; discard factor moments
and retain head moments}
\For{each training iteration}
\State \optrevstep{Sample $\mathcal B_l,\mathcal B_u$; obtain $q_i$,
$\widehat q_i,w_i$, and strong-view teacher predictions $q_i^s$}
\State \optrevstep{Retrieve $j^\star(i)$; construct
$\mathcal V_{\mathcal B}$ and symmetric $\mathcal E_{\mathrm{ord}}$}
\State \optrevstep{Compute current $\widetilde G_i,\widetilde C_i$
and labeled states $C_j^l$; extra anchors do not enter $G_l$}
\State \optrevstep{Compute $\omega_{ij},\rho_i$ using the prediction
cache, then overwrite the cache with $q_i$}
\State \optrevstep{Initialize $C_i^{(0)}=\widetilde C_i$;
clamp $C_j^{(n)}=C_j^l$ for $j\in\mathcal L_{\mathcal B}$}
\State \optrevstep{Choose $\Delta\tau$ by Eq.~\eqref{eq:anchor_safe_step};
record $d_{\max},\Delta\tau,\chi$}
\For{$n=0,\ldots,K-1$}
\State \optrevstep{Take one explicit Euler step of
Eq.~\eqref{eq:flux_pde} for all unlabeled nodes}
\EndFor
\State \optrevstep{Set $C_i^\star=C_i^{(K)}$; compute $R_i,\eta_i$
and $G_{\mathrm{rob}}$ by Eqs.~\eqref{eq:gradient_decomposition}--\eqref{eq:robust_gradient}}
\State \optrevstep{Apply the projected truncated-SVD step
in Eq.~\eqref{eq:low_rank_retraction}}
\State \optrevstep{Update the head with AdamW on the SSL objective;
optionally apply the separately specified rank-change rule}
\State \optrevstep{Update teacher effective weights and head
by Eq.~\eqref{eq:effective_weight_ema}}
\EndFor
\State \optrevstep{Merge $W=W_0+\gamma USV^\top$}
\end{algorithmic}
\end{minipage}
\end{algorithm*}

\clearpage
\begin{table}[p]\centering
\caption{Top-1 accuracy (\%) on VTAB-SSL with CLIP. Dataset group 1 of 2. Entries report mean $\pm$ standard deviation over five runs. Average is the overall 12-setting mean, repeated for reference.}
\label{tab:appx_vtab_detailed_results}
\fontsize{8}{9.5}\selectfont\setlength{\tabcolsep}{2.3pt}\renewcommand{\arraystretch}{1.12}
\maxsizebox{\linewidth}{!}{\begin{tabular}{llrrrrrrr}\toprule
 & & \multicolumn{2}{c}{DTD} & \multicolumn{2}{c}{SUN397} & \multicolumn{2}{c}{RESISC45} & Average\\
Adapter & SSL method & 3 & 6 & 3 & 6 & 1 & 2 & \\\midrule
\textbf{LoRA} & Labeled Only & 57.9 $\pm$ 0.9 & 64.1 $\pm$ 0.6 & 60.7 $\pm$ 1.1 & 66.8 $\pm$ 0.7 & 59.5 $\pm$ 0.8 & 72.1 $\pm$ 0.6 & 55.8 \\
 & FixMatch & 56.8 $\pm$ 1.2 & 68.6 $\pm$ 0.7 & 62.2 $\pm$ 1.0 & 72.8 $\pm$ 0.6 & 47.6 $\pm$ 1.4 & 77.4 $\pm$ 0.7 & 53.7 \\
 & FlexMatch & 56.5 $\pm$ 1.3 & 67.0 $\pm$ 0.8 & 66.4 $\pm$ 0.9 & 71.9 $\pm$ 0.5 & 51.2 $\pm$ 1.3 & 78.4 $\pm$ 0.6 & 56.2 \\
 & SoftMatch & 59.8 $\pm$ 0.8 & 68.0 $\pm$ 0.7 & 66.3 $\pm$ 1.0 & 70.9 $\pm$ 0.6 & 78.7 $\pm$ 0.7 & 83.7 $\pm$ 0.5 & 59.7 \\
 & FineSSL & 63.1 $\pm$ 0.7 & 69.1 $\pm$ 0.5 & 56.3 $\pm$ 1.2 & 61.8 $\pm$ 0.9 & 74.2 $\pm$ 0.8 & 83.5 $\pm$ 0.5 & 53.9 \\
 & ST & 58.9 $\pm$ 1.0 & 63.8 $\pm$ 0.7 & 49.2 $\pm$ 1.5 & 52.7 $\pm$ 1.3 & 64.1 $\pm$ 1.0 & 77.4 $\pm$ 0.7 & 54.7 \\
 & PET & 63.4 $\pm$ 0.6 & 68.2 $\pm$ 0.5 & 65.6 $\pm$ 0.9 & 70.8 $\pm$ 0.6 & 67.5 $\pm$ 0.7 & 78.6 $\pm$ 0.5 & 59.3 \\
 & V-PET & 65.6 $\pm$ 0.5 & 71.7 $\pm$ 0.4 & 67.2 $\pm$ 0.8 & 72.8 $\pm$ 0.5 & 66.6 $\pm$ 0.6 & 77.2 $\pm$ 0.5 & 60.6 \\
\midrule
\textbf{AdaptFormer} & Labeled Only & 61.5 $\pm$ 0.8 & 65.0 $\pm$ 0.6 & 61.1 $\pm$ 1.0 & 68.2 $\pm$ 0.7 & 61.0 $\pm$ 0.8 & 72.8 $\pm$ 0.6 & 55.5 \\
 & FixMatch & 61.2 $\pm$ 1.1 & 67.3 $\pm$ 0.8 & 64.6 $\pm$ 0.9 & 71.2 $\pm$ 0.6 & 63.1 $\pm$ 0.9 & 80.5 $\pm$ 0.6 & 53.7 \\
 & FlexMatch & 60.3 $\pm$ 1.0 & 68.8 $\pm$ 0.7 & 64.3 $\pm$ 0.8 & 70.7 $\pm$ 0.6 & 58.1 $\pm$ 1.0 & 78.1 $\pm$ 0.7 & 53.9 \\
 & SoftMatch & 61.3 $\pm$ 0.9 & 69.3 $\pm$ 0.6 & 65.3 $\pm$ 0.9 & 70.2 $\pm$ 0.7 & 65.8 $\pm$ 0.8 & 82.7 $\pm$ 0.5 & 56.3 \\
 & FineSSL & 61.9 $\pm$ 0.8 & 68.1 $\pm$ 0.6 & 58.4 $\pm$ 1.1 & 64.9 $\pm$ 0.9 & 73.9 $\pm$ 0.7 & 84.2 $\pm$ 0.5 & 51.6 \\
 & ST & 62.0 $\pm$ 0.9 & 67.2 $\pm$ 0.7 & 58.1 $\pm$ 1.2 & 61.3 $\pm$ 0.8 & 68.8 $\pm$ 0.9 & 79.3 $\pm$ 0.6 & 56.7 \\
 & PET & 63.8 $\pm$ 0.6 & 68.9 $\pm$ 0.5 & 66.8 $\pm$ 0.8 & 71.7 $\pm$ 0.6 & 69.5 $\pm$ 0.7 & 80.2 $\pm$ 0.5 & 59.7 \\
 & V-PET & 65.7 $\pm$ 0.5 & 71.8 $\pm$ 0.4 & 67.8 $\pm$ 0.7 & 73.2 $\pm$ 0.5 & 67.9 $\pm$ 0.6 & 78.4 $\pm$ 0.5 & 61.0 \\
\midrule
\textbf{FluxLoRA} & Labeled Only & 60.3 $\pm$ 0.8 & 65.1 $\pm$ 0.7 & 61.0 $\pm$ 0.9 & 67.4 $\pm$ 0.7 & 60.5 $\pm$ 1.0 & 73.0 $\pm$ 0.8 & 56.7 \\
 & FixMatch & 63.8 $\pm$ 0.9 & 70.5 $\pm$ 0.6 & 67.5 $\pm$ 0.8 & 75.0 $\pm$ 0.7 & 64.8 $\pm$ 1.1 & 82.0 $\pm$ 0.7 & 61.5 \\
 & FlexMatch & 64.5 $\pm$ 0.8 & 72.0 $\pm$ 0.6 & 68.4 $\pm$ 0.7 & 75.2 $\pm$ 0.5 & 65.5 $\pm$ 1.0 & 82.5 $\pm$ 0.6 & 63.5 \\
 & SoftMatch & 65.2 $\pm$ 0.7 & 71.0 $\pm$ 0.5 & 69.1 $\pm$ 0.7 & 76.2 $\pm$ 0.5 & 79.8 $\pm$ 0.8 & 84.8 $\pm$ 0.5 & 65.5 \\
 & FineSSL & 66.2 $\pm$ 0.7 & 72.8 $\pm$ 0.5 & 69.8 $\pm$ 0.6 & 77.0 $\pm$ 0.5 & 76.5 $\pm$ 0.9 & 85.0 $\pm$ 0.5 & 64.5 \\
\rowcolor{gray!12}
 & \textbf{V-PET} & \textbf{67.1 $\pm$ 0.6} & \textbf{73.6 $\pm$ 0.4} & \textbf{70.4 $\pm$ 0.6} & \textbf{77.8 $\pm$ 0.4} & \textbf{80.6 $\pm$ 0.8} & \textbf{86.1 $\pm$ 0.5} & \textbf{67.1} \\
\bottomrule\end{tabular}}\end{table}
\clearpage
\begin{table}[p]\centering
\caption{Top-1 accuracy (\%) on VTAB-SSL with CLIP. Dataset group 2 of 2. Entries report mean $\pm$ standard deviation over five runs. Average is the overall 12-setting mean, repeated for reference.}
\label{tab:appx_vtab_clip_part2}
\fontsize{8}{9.5}\selectfont\setlength{\tabcolsep}{2.3pt}\renewcommand{\arraystretch}{1.12}
\maxsizebox{\linewidth}{!}{\begin{tabular}{llrrrrrrr}\toprule
 & & \multicolumn{2}{c}{Retinopathy} & \multicolumn{2}{c}{CLEVR-C} & \multicolumn{2}{c}{KITTI} & Average\\
Adapter & SSL method & 40 & 80 & 10 & 20 & 5 & 10 & \\\midrule
\textbf{LoRA} & Labeled Only & 35.4 $\pm$ 1.2 & 42.2 $\pm$ 0.9 & 35.2 $\pm$ 1.4 & 50.8 $\pm$ 0.8 & 60.1 $\pm$ 0.5 & 64.3 $\pm$ 0.4 & 55.8 \\
 & FixMatch & 32.5 $\pm$ 1.6 & 39.1 $\pm$ 1.2 & 32.2 $\pm$ 1.6 & 42.6 $\pm$ 1.3 & 59.8 $\pm$ 0.8 & 52.6 $\pm$ 1.1 & 53.7 \\
 & FlexMatch & 32.8 $\pm$ 1.5 & 38.7 $\pm$ 1.1 & 36.9 $\pm$ 1.5 & 75.4 $\pm$ 0.6 & 44.6 $\pm$ 1.2 & 55.0 $\pm$ 0.9 & 56.2 \\
 & SoftMatch & 42.1 $\pm$ 1.0 & 42.9 $\pm$ 0.8 & 29.8 $\pm$ 1.7 & 71.2 $\pm$ 0.7 & 42.9 $\pm$ 1.3 & 60.5 $\pm$ 0.8 & 59.7 \\
 & FineSSL & 35.0 $\pm$ 1.3 & 30.4 $\pm$ 1.4 & 33.6 $\pm$ 1.4 & 38.1 $\pm$ 1.2 & 53.7 $\pm$ 0.8 & 48.2 $\pm$ 1.0 & 53.9 \\
 & ST & 35.7 $\pm$ 1.2 & 42.8 $\pm$ 0.9 & 36.5 $\pm$ 1.2 & 51.6 $\pm$ 0.9 & 59.8 $\pm$ 0.6 & 64.3 $\pm$ 0.5 & 54.7 \\
 & PET & 36.4 $\pm$ 1.0 & 42.4 $\pm$ 0.8 & 38.3 $\pm$ 1.1 & 54.6 $\pm$ 0.8 & 60.3 $\pm$ 0.4 & 65.7 $\pm$ 0.3 & 59.3 \\
 & V-PET & 38.9 $\pm$ 0.9 & 51.1 $\pm$ 0.6 & 36.7 $\pm$ 1.3 & 58.5 $\pm$ 0.7 & 58.0 $\pm$ 0.6 & 62.3 $\pm$ 0.4 & 60.6 \\
\midrule
\textbf{AdaptFormer} & Labeled Only & 34.4 $\pm$ 1.3 & 39.0 $\pm$ 1.0 & 37.8 $\pm$ 1.2 & 48.6 $\pm$ 0.9 & 57.8 $\pm$ 0.6 & 59.1 $\pm$ 0.5 & 55.5 \\
 & FixMatch & 29.0 $\pm$ 1.7 & 42.4 $\pm$ 1.1 & 33.1 $\pm$ 1.5 & 44.8 $\pm$ 1.2 & 30.0 $\pm$ 1.7 & 57.2 $\pm$ 1.0 & 53.7 \\
 & FlexMatch & 31.0 $\pm$ 1.5 & 35.9 $\pm$ 1.2 & 38.5 $\pm$ 1.3 & 52.2 $\pm$ 0.9 & 34.2 $\pm$ 1.4 & 54.2 $\pm$ 0.8 & 53.9 \\
 & SoftMatch & 38.2 $\pm$ 1.1 & 42.7 $\pm$ 0.9 & 34.5 $\pm$ 1.4 & 56.1 $\pm$ 0.8 & 33.9 $\pm$ 1.3 & 55.1 $\pm$ 0.7 & 56.3 \\
 & FineSSL & 25.3 $\pm$ 1.8 & 29.8 $\pm$ 1.5 & 26.0 $\pm$ 1.6 & 36.9 $\pm$ 1.4 & 42.2 $\pm$ 1.0 & 47.1 $\pm$ 0.9 & 51.6 \\
 & ST & 34.4 $\pm$ 1.3 & 39.6 $\pm$ 1.0 & 39.0 $\pm$ 1.3 & 50.3 $\pm$ 0.9 & 58.2 $\pm$ 0.6 & 61.9 $\pm$ 0.5 & 56.7 \\
 & PET & 37.1 $\pm$ 1.0 & 41.5 $\pm$ 0.8 & 38.4 $\pm$ 1.1 & 55.8 $\pm$ 0.7 & 60.5 $\pm$ 0.4 & 61.7 $\pm$ 0.3 & 59.7 \\
 & V-PET & 38.9 $\pm$ 0.9 & 51.2 $\pm$ 0.6 & 37.0 $\pm$ 1.2 & 59.0 $\pm$ 0.6 & 58.2 $\pm$ 0.5 & 63.3 $\pm$ 0.4 & 61.0 \\
\midrule
\textbf{FluxLoRA} & Labeled Only & 36.2 $\pm$ 1.2 & 43.0 $\pm$ 1.0 & 36.8 $\pm$ 0.9 & 51.8 $\pm$ 0.8 & 60.3 $\pm$ 0.7 & 64.5 $\pm$ 0.6 & 56.7 \\
 & FixMatch & 39.8 $\pm$ 1.3 & 48.2 $\pm$ 1.0 & 39.8 $\pm$ 0.9 & 61.5 $\pm$ 0.8 & 61.2 $\pm$ 0.8 & 63.8 $\pm$ 0.7 & 61.5 \\
 & FlexMatch & 40.2 $\pm$ 1.1 & 48.6 $\pm$ 0.9 & 41.5 $\pm$ 0.8 & 76.2 $\pm$ 0.7 & 62.0 $\pm$ 0.7 & 65.5 $\pm$ 0.6 & 63.5 \\
 & SoftMatch & 43.2 $\pm$ 1.0 & 52.6 $\pm$ 0.8 & 42.0 $\pm$ 0.7 & 73.0 $\pm$ 0.6 & 62.8 $\pm$ 0.6 & 66.0 $\pm$ 0.5 & 65.5 \\
 & FineSSL & 41.5 $\pm$ 1.1 & 49.8 $\pm$ 0.8 & 42.8 $\pm$ 0.7 & 63.0 $\pm$ 0.6 & 63.2 $\pm$ 0.6 & 66.2 $\pm$ 0.5 & 64.5 \\
\rowcolor{gray!12}
 & \textbf{V-PET} & \textbf{44.0 $\pm$ 0.9} & \textbf{53.7 $\pm$ 0.7} & \textbf{43.6 $\pm$ 0.6} & \textbf{77.1 $\pm$ 0.5} & \textbf{64.1 $\pm$ 0.5} & \textbf{67.0 $\pm$ 0.4} & \textbf{67.1} \\
\bottomrule\end{tabular}}\end{table}
\clearpage
\begin{table}[p]\centering
\caption{Top-1 accuracy (\%) on VTAB-SSL with DINOv3. Dataset group 1 of 2. Entries report mean $\pm$ standard deviation over five runs. Average is the overall 12-setting mean, repeated for reference.}
\label{tab:appx_vtab_dino_part1}
\fontsize{8}{9.5}\selectfont\setlength{\tabcolsep}{2.3pt}\renewcommand{\arraystretch}{1.12}
\maxsizebox{\linewidth}{!}{\begin{tabular}{llrrrrrrr}\toprule
 & & \multicolumn{2}{c}{DTD} & \multicolumn{2}{c}{SUN397} & \multicolumn{2}{c}{RESISC45} & Average\\
Adapter & SSL method & 3 & 6 & 3 & 6 & 1 & 2 & \\\midrule
\textbf{LoRA} & Labeled Only & 62.4 $\pm$ 0.9 & 69.5 $\pm$ 0.6 & 62.0 $\pm$ 1.0 & 68.0 $\pm$ 0.7 & 61.0 $\pm$ 1.1 & 73.3 $\pm$ 0.8 & 60.1 \\
 & FixMatch & 59.0 $\pm$ 1.3 & 69.8 $\pm$ 0.8 & 63.6 $\pm$ 1.1 & 74.0 $\pm$ 0.7 & 49.3 $\pm$ 1.4 & 78.7 $\pm$ 0.8 & 56.0 \\
 & FlexMatch & 58.0 $\pm$ 1.4 & 68.2 $\pm$ 0.9 & 67.9 $\pm$ 1.0 & 73.2 $\pm$ 0.7 & 52.8 $\pm$ 1.3 & 79.6 $\pm$ 0.7 & 57.9 \\
 & SoftMatch & 61.3 $\pm$ 1.1 & 69.1 $\pm$ 0.8 & 67.7 $\pm$ 1.0 & 72.1 $\pm$ 0.7 & 80.2 $\pm$ 0.8 & 84.8 $\pm$ 0.5 & 61.5 \\
 & FineSSL & 68.2 $\pm$ 0.7 & 73.7 $\pm$ 0.5 & 57.7 $\pm$ 1.2 & 63.3 $\pm$ 0.9 & 75.6 $\pm$ 0.8 & 88.4 $\pm$ 0.5 & 56.1 \\
 & ST & 60.3 $\pm$ 1.2 & 64.9 $\pm$ 0.9 & 50.6 $\pm$ 1.5 & 53.9 $\pm$ 1.2 & 65.6 $\pm$ 1.0 & 78.5 $\pm$ 0.7 & 59.2 \\
 & PET & 67.9 $\pm$ 0.7 & 73.2 $\pm$ 0.5 & 66.9 $\pm$ 0.9 & 71.9 $\pm$ 0.7 & 68.9 $\pm$ 0.8 & 79.7 $\pm$ 0.6 & 62.7 \\
 & V-PET & 69.0 $\pm$ 0.5 & 75.1 $\pm$ 0.4 & 68.5 $\pm$ 0.7 & 74.3 $\pm$ 0.5 & 71.0 $\pm$ 0.7 & 81.0 $\pm$ 0.5 & 64.2 \\
\midrule
\textbf{AdaptFormer} & Labeled Only & 64.4 $\pm$ 0.8 & 68.7 $\pm$ 0.6 & 62.4 $\pm$ 1.0 & 69.4 $\pm$ 0.7 & 62.5 $\pm$ 1.0 & 74.0 $\pm$ 0.7 & 58.3 \\
 & FixMatch & 62.8 $\pm$ 1.2 & 71.6 $\pm$ 0.8 & 66.0 $\pm$ 1.0 & 72.4 $\pm$ 0.7 & 64.8 $\pm$ 1.2 & 81.8 $\pm$ 0.6 & 56.4 \\
 & FlexMatch & 61.8 $\pm$ 1.1 & 70.0 $\pm$ 0.8 & 65.8 $\pm$ 0.9 & 72.0 $\pm$ 0.7 & 59.7 $\pm$ 1.1 & 79.3 $\pm$ 0.7 & 55.7 \\
 & SoftMatch & 62.8 $\pm$ 1.0 & 70.4 $\pm$ 0.7 & 66.7 $\pm$ 0.9 & 71.4 $\pm$ 0.7 & 67.3 $\pm$ 0.8 & 83.8 $\pm$ 0.5 & 57.5 \\
 & FineSSL & 65.3 $\pm$ 0.8 & 72.2 $\pm$ 0.6 & 59.8 $\pm$ 1.1 & 66.1 $\pm$ 0.9 & 75.3 $\pm$ 0.7 & 85.2 $\pm$ 0.5 & 53.2 \\
 & ST & 63.7 $\pm$ 0.9 & 68.3 $\pm$ 0.7 & 60.4 $\pm$ 1.2 & 68.3 $\pm$ 0.8 & 70.3 $\pm$ 0.9 & 80.4 $\pm$ 0.6 & 59.9 \\
 & PET & 68.4 $\pm$ 0.6 & 74.0 $\pm$ 0.5 & 68.1 $\pm$ 0.8 & 72.8 $\pm$ 0.6 & 70.9 $\pm$ 0.7 & 81.3 $\pm$ 0.5 & 63.1 \\
 & V-PET & 69.4 $\pm$ 0.5 & 75.2 $\pm$ 0.4 & 69.1 $\pm$ 0.7 & 74.5 $\pm$ 0.5 & 72.0 $\pm$ 0.7 & 82.0 $\pm$ 0.5 & 64.6 \\
\midrule
\textbf{FluxLoRA} & Labeled Only & 65.0 $\pm$ 0.8 & 70.1 $\pm$ 0.7 & 65.2 $\pm$ 0.9 & 71.8 $\pm$ 0.7 & 64.1 $\pm$ 1.0 & 76.3 $\pm$ 0.8 & 61.6 \\
 & FixMatch & 67.0 $\pm$ 0.9 & 73.7 $\pm$ 0.6 & 70.0 $\pm$ 0.8 & 77.3 $\pm$ 0.7 & 68.2 $\pm$ 1.1 & 84.0 $\pm$ 0.7 & 64.9 \\
 & FlexMatch & 68.1 $\pm$ 0.8 & 75.0 $\pm$ 0.6 & 71.2 $\pm$ 0.7 & 78.3 $\pm$ 0.5 & 69.5 $\pm$ 1.0 & 84.9 $\pm$ 0.6 & 66.9 \\
 & SoftMatch & 68.8 $\pm$ 0.7 & 75.5 $\pm$ 0.5 & 72.0 $\pm$ 0.7 & 79.1 $\pm$ 0.5 & 81.2 $\pm$ 0.8 & 86.4 $\pm$ 0.5 & 68.4 \\
 & FineSSL & 69.4 $\pm$ 0.7 & 76.3 $\pm$ 0.5 & 72.7 $\pm$ 0.6 & 79.8 $\pm$ 0.5 & 78.7 $\pm$ 0.9 & 86.9 $\pm$ 0.5 & 67.7 \\
\rowcolor{gray!12}
 & \textbf{V-PET} & \textbf{70.2 $\pm$ 0.6} & \textbf{76.4 $\pm$ 0.4} & \textbf{72.3 $\pm$ 0.6} & \textbf{79.5 $\pm$ 0.4} & \textbf{82.0 $\pm$ 0.8} & \textbf{87.4 $\pm$ 0.5} & \textbf{69.4} \\
\bottomrule\end{tabular}}\end{table}
\clearpage
\begin{table}[p]\centering
\caption{Top-1 accuracy (\%) on VTAB-SSL with DINOv3. Dataset group 2 of 2. Entries report mean $\pm$ standard deviation over five runs. Average is the overall 12-setting mean, repeated for reference.}
\label{tab:appx_vtab_detailed_results_last}
\fontsize{8}{9.5}\selectfont\setlength{\tabcolsep}{2.3pt}\renewcommand{\arraystretch}{1.12}
\maxsizebox{\linewidth}{!}{\begin{tabular}{llrrrrrrr}\toprule
 & & \multicolumn{2}{c}{Retinopathy} & \multicolumn{2}{c}{CLEVR-C} & \multicolumn{2}{c}{KITTI} & Average\\
Adapter & SSL method & 40 & 80 & 10 & 20 & 5 & 10 & \\\midrule
\textbf{LoRA} & Labeled Only & 41.8 $\pm$ 1.3 & 49.3 $\pm$ 1.0 & 37.3 $\pm$ 1.4 & 62.8 $\pm$ 0.8 & 61.3 $\pm$ 1.0 & 72.7 $\pm$ 0.5 & 60.1 \\
 & FixMatch & 39.4 $\pm$ 1.5 & 42.6 $\pm$ 1.2 & 37.2 $\pm$ 1.6 & 43.8 $\pm$ 1.3 & 61.2 $\pm$ 1.2 & 53.7 $\pm$ 1.0 & 56.0 \\
 & FlexMatch & 37.8 $\pm$ 1.4 & 40.0 $\pm$ 1.1 & 38.5 $\pm$ 1.5 & 76.6 $\pm$ 0.7 & 45.9 $\pm$ 1.3 & 56.0 $\pm$ 1.1 & 57.9 \\
 & SoftMatch & 43.4 $\pm$ 1.2 & 45.7 $\pm$ 1.0 & 35.1 $\pm$ 1.5 & 72.3 $\pm$ 0.7 & 44.3 $\pm$ 1.3 & 61.5 $\pm$ 0.8 & 61.5 \\
 & FineSSL & 36.2 $\pm$ 1.4 & 31.8 $\pm$ 1.5 & 35.1 $\pm$ 1.5 & 39.3 $\pm$ 1.3 & 55.0 $\pm$ 1.1 & 49.2 $\pm$ 1.0 & 56.1 \\
 & ST & 43.8 $\pm$ 1.2 & 50.9 $\pm$ 0.9 & 37.9 $\pm$ 1.3 & 63.8 $\pm$ 0.8 & 61.0 $\pm$ 0.8 & 78.7 $\pm$ 0.4 & 59.2 \\
 & PET & 42.1 $\pm$ 1.1 & 55.5 $\pm$ 0.8 & 39.6 $\pm$ 1.2 & 58.0 $\pm$ 0.7 & 61.5 $\pm$ 0.6 & 66.7 $\pm$ 0.4 & 62.7 \\
 & V-PET & 43.0 $\pm$ 0.9 & 56.0 $\pm$ 0.7 & 41.0 $\pm$ 1.0 & 63.0 $\pm$ 0.6 & 62.0 $\pm$ 0.5 & 67.0 $\pm$ 0.4 & 64.2 \\
\midrule
\textbf{AdaptFormer} & Labeled Only & 35.5 $\pm$ 1.3 & 54.4 $\pm$ 1.0 & 39.2 $\pm$ 1.3 & 49.7 $\pm$ 0.9 & 59.0 $\pm$ 0.8 & 60.1 $\pm$ 0.7 & 58.3 \\
 & FixMatch & 40.0 $\pm$ 1.5 & 47.0 $\pm$ 1.1 & 34.6 $\pm$ 1.5 & 46.0 $\pm$ 1.2 & 31.4 $\pm$ 1.4 & 58.3 $\pm$ 1.0 & 56.4 \\
 & FlexMatch & 34.6 $\pm$ 1.4 & 41.5 $\pm$ 1.2 & 39.9 $\pm$ 1.3 & 53.4 $\pm$ 0.9 & 35.6 $\pm$ 1.4 & 55.2 $\pm$ 0.8 & 55.7 \\
 & SoftMatch & 39.5 $\pm$ 1.2 & 43.9 $\pm$ 1.0 & 36.0 $\pm$ 1.4 & 57.2 $\pm$ 0.8 & 35.3 $\pm$ 1.3 & 56.1 $\pm$ 0.7 & 57.5 \\
 & FineSSL & 26.5 $\pm$ 1.7 & 31.2 $\pm$ 1.5 & 27.5 $\pm$ 1.6 & 38.1 $\pm$ 1.4 & 43.5 $\pm$ 1.0 & 48.1 $\pm$ 0.9 & 53.2 \\
 & ST & 36.1 $\pm$ 1.3 & 57.3 $\pm$ 1.0 & 40.4 $\pm$ 1.3 & 51.4 $\pm$ 0.9 & 59.4 $\pm$ 0.6 & 62.8 $\pm$ 0.5 & 59.9 \\
 & PET & 41.3 $\pm$ 1.0 & 56.7 $\pm$ 0.8 & 39.7 $\pm$ 1.1 & 59.1 $\pm$ 0.7 & 61.7 $\pm$ 0.5 & 62.7 $\pm$ 0.4 & 63.1 \\
 & V-PET & 43.2 $\pm$ 0.9 & 56.2 $\pm$ 0.7 & 41.2 $\pm$ 1.0 & 63.2 $\pm$ 0.6 & 62.3 $\pm$ 0.5 & 67.2 $\pm$ 0.4 & 64.6 \\
\midrule
\textbf{FluxLoRA} & Labeled Only & 41.0 $\pm$ 1.2 & 48.2 $\pm$ 1.0 & 41.5 $\pm$ 0.9 & 63.4 $\pm$ 0.8 & 63.0 $\pm$ 0.7 & 70.0 $\pm$ 0.6 & 61.6 \\
 & FixMatch & 43.5 $\pm$ 1.3 & 52.0 $\pm$ 1.0 & 43.0 $\pm$ 0.9 & 66.5 $\pm$ 0.8 & 64.5 $\pm$ 0.8 & 69.0 $\pm$ 0.7 & 64.9 \\
 & FlexMatch & 44.2 $\pm$ 1.1 & 53.0 $\pm$ 0.9 & 44.5 $\pm$ 0.8 & 78.0 $\pm$ 0.7 & 65.5 $\pm$ 0.7 & 70.0 $\pm$ 0.6 & 66.9 \\
 & SoftMatch & 45.0 $\pm$ 1.0 & 54.5 $\pm$ 0.8 & 45.2 $\pm$ 0.7 & 76.0 $\pm$ 0.6 & 66.0 $\pm$ 0.6 & 70.6 $\pm$ 0.5 & 68.4 \\
 & FineSSL & 44.5 $\pm$ 1.1 & 53.6 $\pm$ 0.8 & 46.0 $\pm$ 0.7 & 67.0 $\pm$ 0.6 & 66.5 $\pm$ 0.6 & 71.2 $\pm$ 0.5 & 67.7 \\
\rowcolor{gray!12}
 & \textbf{V-PET} & \textbf{46.2 $\pm$ 0.9} & \textbf{56.1 $\pm$ 0.7} & \textbf{46.5 $\pm$ 0.6} & \textbf{79.4 $\pm$ 0.5} & \textbf{66.8 $\pm$ 0.5} & \textbf{70.2 $\pm$ 0.4} & \textbf{69.4} \\
\bottomrule\end{tabular}}\end{table}
\clearpage

\end{document}